\documentclass[11pt]{article}
\usepackage[T1]{fontenc}
\usepackage{lmodern}
\usepackage{microtype}
\usepackage{amsmath, amsthm, amssymb}
\usepackage{mathtools}
\usepackage[margin=1in]{geometry}
\usepackage{graphicx}
\usepackage{bm}
\usepackage{tikz}
\usetikzlibrary{arrows.meta, calc, decorations.markings, decorations.pathreplacing, decorations.pathmorphing, positioning, backgrounds}
\definecolor{truthcol}{RGB}{31,119,180}
\definecolor{freecol}{RGB}{230,115,25}
\definecolor{fbcol}{RGB}{230,115,25}
\definecolor{blendcol}{RGB}{140,90,170}
\definecolor{noisecol}{RGB}{125,180,220}
\definecolor{gapcol}{RGB}{190,190,190}
\definecolor{errcol}{RGB}{200,30,30}

\tikzset{
  rnnar/.style={-{Latex[length=2mm]}},
  rnnin/.style={rnnar,line width=1pt,preaction={draw=white,line width=3pt,-}},
  rnningap/.style={rnnar,line width=1pt,preaction={draw=gapcol!35,line width=3pt,-}},
}
\newcommand{\rnncols}[1]{%
  \foreach \c [count=\i] in {#1}{%
    \pgfmathsetmacro{\xx}{3.6*\i}
    \pgfmathtruncatemacro{\iz}{\i-1}
    \ifnum\i=1 \def\rnnhd{black!30}\def\rnnht{black!40}\else\def\rnnhd{black!75}\def\rnnht{black}\fi
    \node[circle,draw=\rnnhd,text=\rnnht,line width=0.9pt,fill=white,minimum size=0.83cm,inner sep=0pt] (h\i) at (\xx,0) {$h_{\iz}$};
    \def\pf{white}\def\pd{black!60}%
    \if F\c \def\pf{fbcol!25}\def\pd{fbcol!75!black}\fi
    \if M\c \def\pf{fbcol!25}\def\pd{fbcol!75!black}\fi
    \if B\c \def\pf{fbcol!25}\def\pd{fbcol!75!black}\fi
    \def\rnnpt{black}\ifnum\i=1 \def\pd{black!30}\def\pf{white}\def\rnnpt{black!40}\fi
    \node[circle,draw=\pd,text=\rnnpt,line width=0.8pt,fill=\pf,minimum size=0.73cm,inner sep=0pt] (p\i) at (\xx,-2.6) {$\hat x_{\iz}$};
    \ifnum\i=1
      \node[circle,draw=black!30,text=black!40,line width=0.6pt,fill=white,minimum size=0.73cm,inner sep=0pt] (o\i) at (\xx,-4.9) {$\bar x_{\iz}$};
    \else
      \if T\c \node[circle,fill=truthcol!25,draw=truthcol!75!black,line width=0.8pt,minimum size=0.73cm,inner sep=0pt] (o\i) at (\xx,-4.9) {$\bar x_{\iz}$};\fi
      \if B\c \node[circle,fill=truthcol!25,draw=truthcol!75!black,line width=0.8pt,minimum size=0.73cm,inner sep=0pt] (o\i) at (\xx,-4.9) {$\bar x_{\iz}$};\fi
      \if N\c \node[circle,fill=noisecol!25,draw=noisecol!75!black,line width=0.8pt,minimum size=0.73cm,inner sep=0pt] (o\i) at (\xx,-4.9) {$\bar x_{\iz}$};\fi
      \if F\c \node[circle,draw=truthcol!70,line width=0.6pt,fill=white,minimum size=0.73cm,inner sep=0pt] (o\i) at (\xx,-4.9) {$\bar x_{\iz}$};\fi
      \if M\c \node[circle,draw=black!35,dashed,line width=0.8pt,fill=white,minimum size=0.73cm,inner sep=0pt,text=black!45] (o\i) at (\xx,-4.9) {?};\fi
    \fi
  }
  \begin{scope}[on background layer]
  \foreach \c [count=\i] in {#1}{%
    \pgfmathtruncatemacro{\j}{\i-1}
    \ifnum\i>1
      \ifnum\i=2 \draw[rnnar,line width=1pt,black!30] (h\j) -- (h\i);\else
      \draw[rnnar,line width=1pt,black!75] (h\j) -- (h\i);\fi
      \ifnum\i=2 \draw[rnnar,line width=0.8pt,black!25] (h\j.-40) -- (p\i.135);\else
      \draw[rnnar,line width=0.8pt,black!55] (h\j.-40) -- (p\i.135);\fi
      \if T\c \draw[rnnin,truthcol] (o\i.west) to[out=175,in=205,looseness=1.25] (h\i.200);\fi
      \if N\c \draw[rnnin,noisecol!85!black,decorate,decoration={snake,amplitude=0.7pt,segment length=4pt,pre length=1pt,post length=2.5mm}] (o\i.west) to[out=175,in=205,looseness=1.25] (h\i.200);\fi
      \if F\c \draw[rnnin,fbcol] (p\i.190) to[out=160,in=200,looseness=1.8] (h\i.210);\fi
      \if M\c \draw[rnningap,fbcol] (p\i.190) to[out=160,in=200,looseness=1.8] (h\i.210);\fi
      \if B\c
        \draw[rnnin,blendcol] (o\i.west) to[out=175,in=205,looseness=1.25] (h\i.200);
        \draw[rnnin,blendcol] (p\i.190) to[out=160,in=200,looseness=1.8] (h\i.210);
      \fi
    \fi
  }
  \end{scope}}
\newcommand{\rnngap}[2]{%
  \begin{scope}[on background layer]
    \fill[gapcol!35,rounded corners=4pt] ({3.6*#1-1.9},1.0) rectangle ({3.6*#2+1.2},-5.8);
  \end{scope}
  \node[black!60,anchor=north,inner sep=1pt] at ({1.8*(#1+#2)-0.35},-5.85) {no data};}

\newcommand{\rnnpanel}[3]{%
\begin{tikzpicture}[x=0.5cm,y=0.5cm]
  \useasboundingbox (2.2,1.25) rectangle (23.6,-7.0);
  #3
  \rnncols{#1}
\end{tikzpicture}}

\newcommand{\identityfig}{%
\begin{tikzpicture}[x=1.25cm,y=0.42cm,
  declare function={xb(\t)=sin(0.85*\t r)+0.06*\t;
                    tf(\t)=xb(\t)+1.0*(1-exp(-1.5*\t))+0.03*\t*\t;
                    au(\t)=xb(\t)+2.5*(1-exp(-1.5*\t))+0.075*\t*\t;}]
  \fill[fbcol!10] plot[domain=0:8,samples=200] (\x,{au(\x)}) -- plot[domain=8:0,samples=200] (\x,{tf(\x)}) -- cycle;
  \fill[truthcol!12] plot[domain=0:8,samples=200] (\x,{tf(\x)}) -- plot[domain=8:0,samples=200] (\x,{xb(\x)}) -- cycle;
  \draw[line width=1.1pt,black!80] plot[domain=0:8,samples=200] (\x,{xb(\x)});
  \draw[line width=1.2pt,truthcol!80!black,dash pattern=on 4.5pt off 2.5pt] plot[domain=0:8,samples=200] (\x,{tf(\x)});
  \foreach \t in {0,...,7}{%
    \pgfmathsetmacro{\ya}{xb(\t)}\pgfmathsetmacro{\yb}{tf(\t+1)}
    \draw[-{Latex[length=1.8mm]},line width=0.7pt,truthcol,shorten <=2.5pt,shorten >=3.2pt] (\t,\ya) to[bend right=10] (\t+1,\yb);}
  \foreach \t in {1,...,8}{\filldraw[fill=truthcol!25,draw=truthcol!75!black,line width=0.7pt] (\t,{tf(\t)}) circle (2.7pt);}
  \draw[line width=1.2pt,freecol] plot[domain=0:8,samples=200] (\x,{au(\x)});
  \foreach \t in {1,...,8}{\filldraw[fill=fbcol!25,draw=fbcol!75!black,line width=0.7pt] (\t,{au(\t)}) circle (2.7pt);}
  \foreach \t in {1,...,8}{\fill[black] (\t,{xb(\t)}) circle (2.3pt);}
  \fill[black] (0,0) circle (3pt) node[above left] {same start};
  \pgfmathsetmacro{\ye}{xb(8)}\pgfmathsetmacro{\yt}{tf(8)}\pgfmathsetmacro{\ya}{au(8)}
  \draw[-{Latex[length=2mm]},truthcol!80!black,line width=1.1pt,shorten <=3pt,shorten >=3.5pt] (8,\ye) -- (8,\yt);
  \node[truthcol!80!black,anchor=west,inner sep=1pt,xshift=4pt] at (8,{(\ye+\yt)/2}) {$e^x$};
  \draw[-{Latex[length=2mm]},fbcol!80!black,line width=1.1pt,shorten <=3.5pt,shorten >=3.5pt] (8,\yt) -- (8,\ya);
  \node[fbcol!80!black,anchor=west,inner sep=1pt,xshift=4pt] at (8,{(\yt+\ya)/2}) {$d^x$};
  \node[black,anchor=west,xshift=4pt] at (8,\ye) {$\bar x$};
  \node[truthcol!80!black,anchor=west,xshift=4pt] at (8,\yt) {$\hat x^{\mathrm{TF}}$};
  \node[fbcol!80!black,anchor=west,xshift=4pt] at (8,\ya) {$\hat x$};
  \begin{scope}[shift={(0.35,8.2)}]
    \draw[freecol,line width=1.2pt] (-0.15,0) -- (0.15,0);
    \filldraw[fill=fbcol!25,draw=fbcol!75!black,line width=0.7pt] (0,0) circle (2.7pt); \node[anchor=west] at (0.22,0) {autonomous $\hat x_t$};
    \draw[truthcol!80!black,line width=1.2pt,dash pattern=on 3pt off 2pt] (-0.15,-1.35) -- (0.15,-1.35);
    \filldraw[fill=truthcol!25,draw=truthcol!75!black,line width=0.7pt] (0,-1.35) circle (2.7pt); \node[anchor=west] at (0.22,-1.35) {teacher-forced $\hat x^{\mathrm{TF}}_t$};
    \draw[black!80,line width=1.1pt] (-0.15,-2.7) -- (0.15,-2.7);
    \fill[black] (0,-2.7) circle (2.3pt); \node[anchor=west] at (0.22,-2.7) {data $\bar x_t$};
  \end{scope}
\end{tikzpicture}}

\newcommand{\jacobianchain}{%
\begin{tikzpicture}[node distance=0.45cm,
   st/.style={circle,draw=black!70,line width=0.8pt,minimum size=1.12cm,inner sep=0pt},
   jb/.style={rounded corners=2pt,fill=truthcol!15,draw=truthcol,line width=0.8pt,minimum height=0.8cm,inner sep=3pt},
   ar/.style={-{Latex[length=2mm]},line width=0.9pt,black!70}]
  \node[st,fill=errcol!15,draw=errcol] (x) {$\delta x_s$};
  \node[jb,right=of x] (j1) {$J_{hx}^{(s)}$};
  \node[st,right=of j1] (h1) {$\delta h_s$};
  \node[jb,right=of h1] (j2) {$J_{hh}^{(s)}$};
  \node[right=of j2] (dots) {$\cdots$};
  \node[jb,right=of dots] (j3) {$J_{hh}^{(t-1)}$};
  \node[st,right=of j3] (h2) {$\delta h_t$};
  \node[jb,right=of h2] (j4) {$J_{xh}^{(t)}$};
  \node[st,right=of j4,fill=freecol!20,draw=freecol] (d) {$d^x_{t+1}$};
  \foreach \a/\b in {x/j1,j1/h1,h1/j2,j2/dots,dots/j3,j3/h2,h2/j4,j4/d} \draw[ar] (\a) -- (\b);
  \draw[decorate,decoration={brace,amplitude=5pt},line width=0.8pt]
     ([yshift=0.35cm]j1.north west) -- ([yshift=0.35cm]j4.north east)
     node[midway,above=6pt] {$\mathcal{P}_{t,s}=J_{xh}^{(t)}\Bigl(\prod_{k=s+1}^{t}J_{hh}^{(k-1)}\Bigr)J_{hx}^{(s)}$};
  \node[below=3pt of x,errcol,align=center] {error made\\at step $s$};
  \node[below=3pt of d,freecol!80!black,align=center] {drift seen\\at step $t{+}1$};
  \node[below=3pt of j2,align=center,black!70] {one Jacobian\\per step};
\end{tikzpicture}}

\usepackage{subcaption}
\usepackage{float}
\usepackage{booktabs}
\usepackage{caption}
\usepackage{url}
\usepackage{tabularx}
\usepackage{rotating}
\usepackage[round,authoryear]{natbib}
\usepackage[colorlinks=true,linkcolor=blue,citecolor=blue,urlcolor=blue]{hyperref}
\usepackage[capitalise,noabbrev]{cleveref}

\newtheorem{proposition}{Proposition}
\theoremstyle{remark}

\title{Teacher Forcing Variants as Implicit Regularizers:\\
A Perturbation Analysis with Application to Opportunistic Teacher Forcing}
\author{Sutashu Tomonaga, Kenji Doya\\
Okinawa Institute of Science and Technology Graduate University (OIST)\\
Onna, Okinawa, Japan\\
\texttt{sutashu.tomonaga@oist.jp}, \texttt{doya@oist.jp}
}
\date{}

\begin{document}

\maketitle

\begin{abstract}
Recurrent neural networks (RNNs) for sequence modeling and dynamical system reconstruction are most commonly trained with teacher forcing (TF), which is easy to optimize but suffers from exposure bias: at inference time the model must run autonomously on its own predictions, a regime it never experienced during training. Many methods mix teacher-forced and autonomous training, including input-noise training, scheduled sampling, interpolation between ground truth and prediction in observation space and its latent-space descendant, generalized teacher forcing, and sparse teacher forcing. Each was developed with its own motivation, but what these methods implicitly optimize has not been compared in a common form. We present a perturbation analysis around the teacher-forced trajectory, linearized to first order in the propagated errors with the squared loss kept exact, showing that, under explicit assumptions, these variants can all be read as the pure TF loss plus a data-dependent quadratic regularizer that penalizes local prediction errors propagated through products of Jacobians, with a method-specific weighting. We apply this view to our previously proposed opportunistic teacher forcing (OTF), which runs the model autonomously where observations are missing. In OTF the regularizer acts at full strength inside observation gaps, with weights fixed by the observation pattern, so the only tunable part comes from the forcing variant used within observed intervals (for example, OTF combined with scheduled sampling). Because the gap mask is deterministic, we bound the gap penalty in terms of the gap length. We further discuss how the balance between the TF loss and the regularizer, set implicitly by each method's weighting, offers a lens on overfitting and training failure, with the cross term between base error and autonomous drift as a possible additional effect, and we note an analogy with the Network Information Criterion. The analysis is theoretical; numerical validation is left to forthcoming work.
\end{abstract}

\section{Introduction}
\label{sec:intro}

Recurrent neural networks (RNNs) are a standard tool for sequence modeling and for dynamical system reconstruction (DSR), where the goal is a model that, once trained, reproduces the dynamics of the data-generating process when run autonomously. The natural way to train such a model is to run it autonomously, feeding its own predictions back as inputs, and to backpropagate through time (BPTT). This is notoriously hard to optimize, because gradients through long autonomous rollouts tend to explode or vanish, particularly for chaotic systems \citep{Pascanu2012-zt,Mikhaeil2021-cd}. Teacher forcing (TF) \citep{Williams1989-nc} became the standard remedy: at every step the network receives the ground-truth observation as input and is trained with a mean squared error (MSE) objective. TF is easy to optimize, but it creates a mismatch between training and inference known as exposure bias: at test time the network is fed its own predictions, and errors that it never had to correct during training can compound.

A long line of work, recently very active in DSR, mixes these two extremes. Scheduled sampling (SS) randomly replaces ground-truth inputs by model predictions \citep{Bengio2015-sz}. \citet{Doya1992-wd} fed the network a convex combination of the target and its own output, which he called ``weak'' teacher forcing, and generalized teacher forcing (GTF) \citep{Hess2023-wn} systematically develops this idea for the latent state, with an interpolation strength adapted during training. Sparse teacher forcing (STF) \citep{Mikhaeil2021-cd} replaces the latent state by a data-inferred one at regular intervals. Some of these methods force observations and others force latent states, a distinction that organizes our analysis. For brevity we refer to the interpolation-based methods as interpolated forcing of observations and of latent states, the latter being GTF.
Their motivations differ: SS targets exposure bias, while STF and GTF come with theoretical arguments about gradient stability, choosing the forcing interval from the predictability time of the system and the interpolation strength from bounds on products of Jacobians. Each was developed on its own terms, however, and what these methods implicitly optimize has not been compared in a common form.

A different situation arises when the data themselves are incomplete, as in wearable or clinical recordings with missing samples. Opportunistic teacher forcing (OTF) \citep{Tomonaga2025-xk,Tomonaga2026-xm} uses ground-truth inputs where observations exist and lets the RNN run autonomously across gaps, evaluating the loss only at observed time steps. In this paper, OTF denotes this gap rule only. In practice it is combined with another forcing variant inside observed intervals, such as SS or GTF, and we name such hybrids explicitly (for example, OTF+SS).
This paper asks what these training schemes implicitly optimize, and how they relate to the other members of the TF family.

In the spirit of \citet{Bishop1995-gc}, who showed that training with input noise is equivalent, for small noise amplitude, to Tikhonov regularization, we expand the training loss of each forcing strategy around the pure TF trajectory. Our contributions are:
\begin{itemize}
    \item \textbf{A unified decomposition.} Under a first-order Taylor expansion of the drift (with the squared loss kept exact, see \cref{sec:decomposition}), the training objective of noise forcing, SS, interpolated forcing of observations, OTF, and the latent-space variants (GTF, STF, probabilistic latent forcing) takes the form $\mathcal{L}^{\text{TF}} + R$, where $R = \sum_t \sum_{s\le t} w_{t,s}\,\|\mathcal{P}_{t,s}\,\delta x_s\|^2$ penalizes local prediction errors $\delta x_s$ propagated through the error-propagation operator $\mathcal{P}_{t,s} := \partial \hat{x}_{t+1} / \partial x_s$, the sensitivity of the prediction at time $t+1$ to the input at time $s$ along the TF trajectory, which is a chain of Jacobians from $s$ to $t$. Only the weights $w_{t,s}$ differ between methods. For noise forcing this reproduces known results (\citealt{Bishop1995-gc}; \citealt{Wikner2024-lmnt}; cf.\ \citealt{Lim2021-nrnn} for hidden-state noise); the new part is that the perturbation can be the model's own prediction error (SS, interpolated forcing, OTF), in the same form.
    \item \textbf{OTF as a regularizer fixed by the data inside gaps.} For OTF the weights equal one inside gaps and are set by the observation pattern rather than by a forcing parameter. The tunable part of the regularizer therefore comes only from the variant used within observed intervals, which suggests that its hyperparameter must be matched to the gap-length distribution. Because the OTF mask is deterministic, the off-diagonal terms do not average out; we give a Cauchy--Schwarz upper bound in terms of the gap length and state the diagonal form as an approximation under an explicit decorrelation assumption.
    \item \textbf{Interpreting overfitting and training failure.} Each method sets the balance between $\mathcal{L}^{\text{TF}}$ and $R$ implicitly through its weights. If $R$ is too small during training, propagated errors can grow unchecked at test time; if it is too large, training is dominated by already large propagated errors and the model fails to learn. The decomposition also contains a cross term between the base (TF) error and the autonomous drift. We conjecture that, when the two are correlated, BPTT can lower the training loss by anti-aligning them, which would offer an additional mechanism for overfitting and exposure bias.
    \item \textbf{A heuristic analogy with information criteria.} We note a heuristic analogy between the regularizer and the complexity penalty of the Network Information Criterion (NIC) \citep{Murata1994-ni}, with the base error and drift as analogues of estimation error and generalization gap (\cref{sec:ic-relation}, details in \cref{sec:nic}). We present this as an analogy, not an equivalence.
\end{itemize}

\paragraph{Roadmap.} \Cref{sec:related} reviews related work. \Cref{sec:obs} treats forcing of observation variables: the two extremes of pure TF and pure autonomous driving, the unified regularizer perspective, and its instances for noise forcing, SS, interpolated forcing of observations, and OTF. \Cref{sec:latent-variables} repeats the analysis for forcing of latent variables (GTF, STF, probabilistic latent forcing). \Cref{sec:consequences-cross-term} discusses the balance and cross term and closes with a heuristic relation to information criteria. \Cref{sec:conclusion} concludes and lists limitations, and \cref{sec:nic} details the information-criteria analogy.

\section{Related Work}
\label{sec:related}

\paragraph{Noise injection as regularization.} \citet{Bishop1995-gc} showed that training a feed-forward network with small input noise is equivalent, to leading order, to adding a Tikhonov penalty on the input--output sensitivity. \citet[\S7.5]{Goodfellow2016-dl} state the same equivalence for input noise. For recurrent models the sensitivity is a product of Jacobians over time, and this has been derived before: \citet{Wikner2024-lmnt} showed that open-loop training of a reservoir computer with small input noise is, to linear order, a penalty on products of reservoir Jacobians over the $K$ most recent inputs, which is a generalized Tikhonov term on the trained readout because the reservoir is fixed, and they note that reading closed-loop stability off this open-loop penalty is only heuristic. \citet{Lim2021-nrnn} inject noise into the hidden state of an RNN and show that, for small noise, the expected loss is the clean loss plus a data-dependent regularizer built from products of state-to-state Jacobians and the loss Hessian, plus a term $\hat Q$ that they note can be made negligible for a small step size. The noise-forcing case of our analysis recovers these results in a common notation: for input noise it is the penalty of \citet{Wikner2024-lmnt} up to their fixed reservoir and finite window, and it is the input-noise counterpart of the hidden-state result of \citet{Lim2021-nrnn}, whose $\hat Q$ corresponds to the term $e^\top d^{(2)}$ that we neglect. What differs is the perturbation. In these works it is exogenous noise, whereas scheduled sampling, interpolated forcing and OTF perturb the input by the model's own prediction error, which we treat in the same form with weights $w_{t,s}$. Penalizing input--output Jacobians directly has also been proposed as an explicit regularizer for robustness \citep{Hoffman2019-jr}.

\paragraph{Exposure bias and the teacher forcing family.} TF goes back to \citet{Williams1989-nc}. Scheduled sampling \citep{Bengio2015-sz} mixes ground-truth and predicted inputs stochastically, and professor forcing \citep{Lamb2016-pf} uses an adversarial discriminator to make autonomous and teacher-forced hidden dynamics indistinguishable. Interpolating between predicted and observed inputs dates back at least to \citet{Doya1992-wd}.

\paragraph{Forcing for dynamical system reconstruction.} In DSR, \citet{Mikhaeil2021-cd} related exploding gradients to the Lyapunov spectrum of chaotic systems and proposed STF, \citet{Brenner2022-dend} used an identity-mapping variant that overwrites the observed latent coordinates with data at regular intervals, and \citet{Hess2023-wn} introduced GTF, which controls Jacobian norms through a convex interpolation of latent states, with an interpolation strength that its adaptive variant (aGTF) sets once per training iteration. GTF has recently also been used to stabilize parallel-in-time training of RNNs for DSR \citep{Hess2026-pit}. Error forcing \citep{Erdem-Sagtekin2025-fv} refines latent forcing when the readout is not invertible. Our work does not propose a new forcing scheme; it offers a common objective-level reading of these schemes.

\paragraph{Own-error and rollout-error analyses.} Several works use the model's own output as the perturbation or linearize rollout errors. The pushforward trick of \citet{Brandstetter2022-mpnn} trains a neural PDE solver on a second step whose input is the model's own, detached output, without a Taylor expansion of the loss. \citet{Janvier2026-unrolled} linearize an unrolled neural-ODE trajectory loss in the step size $\Delta t$, not in the perturbation $\delta x$. \citet{Bangera2026-edjm} split the error of an autonomous rollout of a neural PDE emulator into a propagated part and a one-step defect and penalize a Jacobian mismatch along the rollout error; as far as we can tell from the parts we have read, the Jacobians are taken at the true state and there are no weights relating forcing variants. \citet{Ainslie2026-eigen} write the rollout error as a sum of one-step errors multiplied by products of Jacobians along the true trajectory, without writing the training loss as the TF loss plus a penalty.

\paragraph{Jacobian and Lyapunov regularization.} Exploding and vanishing gradients in RNNs are governed by products of Jacobians \citep{Pascanu2012-zt}, and regularizing Lyapunov exponents directly has been proposed to control them \citep{Engelken2023-gf}. The regularizer derived here also acts on Jacobian products, but arises implicitly from the forcing scheme and weights them by propagated prediction errors along the TF trajectory.

\paragraph{Learning from missing or irregular data.} RNN-based approaches to missing data include models that take the missingness pattern as input, such as GRU-D \citep{Che2018-bf} and \citet{Lipton2016-bj}, and continuous-time models for irregular sampling \citep{Rubanova2019-ga,Kidger2020-sp}. OTF \citep{Tomonaga2025-xk,Tomonaga2026-xm} instead leaves the architecture unchanged and runs the model autonomously across gaps; the present paper analyzes what objective this implicitly optimizes. In continuous time, multiple shooting restarts each segment from a free node and penalizes the mismatch at the segment boundaries \citep{Turan2022-ms,Jordana2021-ms}, and CFO \citep{Hou2026-cfo} fits a spline through the snapshots instead of integrating the learned model across the gap; OTF instead lets the model run autonomously there and evaluates the loss only at observed steps.

\paragraph{Information criteria.} AIC \citep{Akaike1974-fi}, TIC \citep{Takeuchi1976-ac}, and NIC \citep{Murata1994-ni} estimate the gap between training and generalization error from a second-order expansion. \Cref{sec:nic} draws an analogy, not an equivalence, between this gap and the drift term of our decomposition.

\section{Forcing Observation Variables}
\label{sec:obs}
\subsection{Pure Teacher Forcing of Observations}

\begin{figure}[htbp]
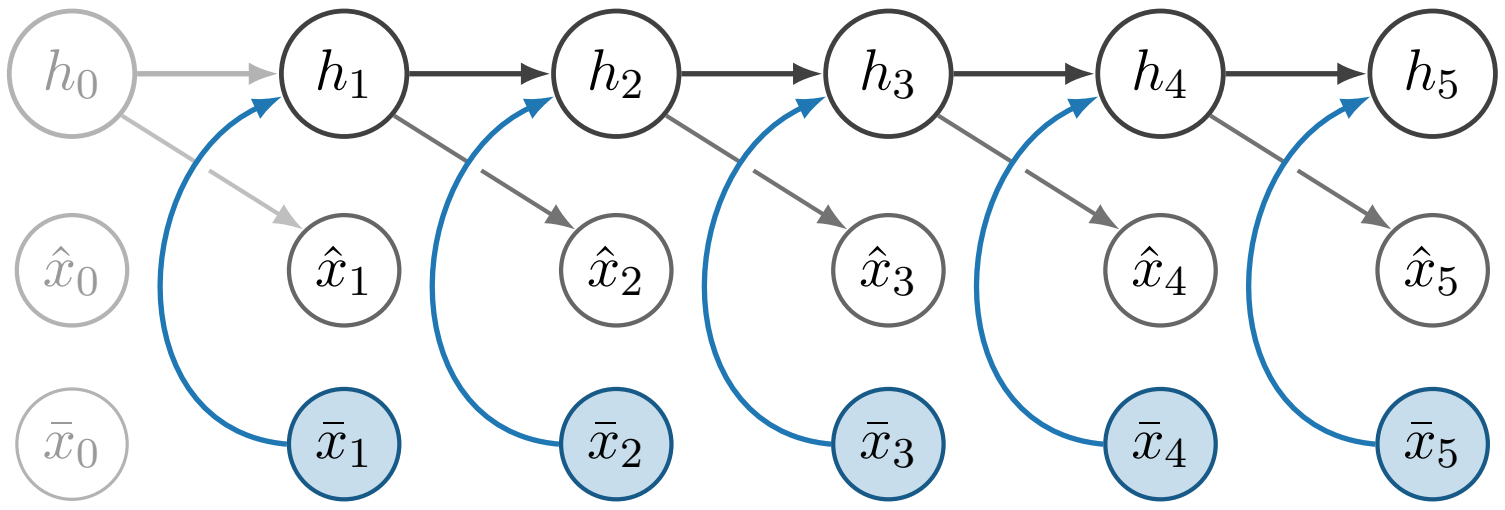

\centering
\rnnpanel{T,T,T,T,T,T}{input:\\ $\tilde x_t=\bar x_t$ at every step}{}
\caption{Pure teacher forcing (schematic). Each column is one time step, showing the hidden state $h_t$ (top), the prediction $\hat x_t=g(h_{t-1})$ (middle, grey arrows), and the observation $\bar x_t$ (bottom); the first column is the initial step. Blue arrows: the ground-truth observation is fed in at every step. The same layout is used for all observation-forcing variants (\cref{fig:panel-at,fig:panel-nf,fig:panel-ss,fig:panel-interp,fig:panel-otf}).}
\label{fig:panel-tf}
\end{figure}

In standard supervised training of RNNs for sequence modeling or DSR, the most common strategy is \emph{pure} TF (also called open-loop or one-step-ahead training, or the series-parallel model in system identification \citep{Narendra1990-ic}). At every time step $t$ during training, the network is fed the \emph{ground-truth} observation $\bar{x}_t$ as input; writing $\tilde{x}_t$ for the input actually fed to the network at step $t$, pure TF sets $\tilde{x}_t = \bar{x}_t$ for all $t$. This removes any dependence on the model's own predictions and ensures that the hidden state evolves along a trajectory that is perfectly aligned with the data (\cref{fig:panel-tf}).

\subsubsection{Definition and Update Equations}

Formally, the state update and output prediction under pure TF are
\begin{equation}
\begin{aligned}
    h_{t} &= f(h_{t-1}, \bar{x}_{t}) \\
    \hat{x}_{t+1} &= g(h_{t}),
\end{aligned}
\end{equation}
where
\begin{itemize}
    \item $f$ is the recurrent transition function (e.g., neural network layer),
    \item $g$ is the output (readout) layer that maps the hidden state to the predicted next observation,
    \item $\bar{x}_{t}$ denotes the ground-truth input at time $t$,
    \item $\hat{x}_{t+1}$ is the model's one-step-ahead prediction.
\end{itemize}
    
    The training objective is the MSE averaged over the entire sequence of length $T$:
    \begin{equation}
        \mathcal{L}^{\text{TF}}
        = \frac{1}{T} \sum_{t=1}^{T} \bigl\| g(h_t) - \bar{x}_{t+1} \bigr\|^2.
    \end{equation}
    Gradients of $\mathcal{L}^{\text{TF}}$ with respect to the model parameters are computed via standard BPTT.

    \subsubsection{Advantages During Training}

    Because the input at every step is the \emph{exact} ground-truth observation, the optimization landscape remains remarkably smooth. The Jacobians $\frac{\partial h_t}{\partial h_{t-1}}$ (and $\frac{\partial h_t}{\partial x_t}$) evaluated along the training trajectory are well-behaved: small changes in the hidden state do not produce explosively large or vanishing gradients. Consequently, gradient descent converges reliably even for long sequences, which is why pure TF has been the default  training paradigm for RNNs since the early days of the field.

\subsubsection{The Fundamental Limitation: Exposure Bias}

At inference time, however, the model must operate \emph{autonomously} (often called ``autoregressive'' or ``closed-loop'' mode). The input at step $t$ is no longer the ground truth $\bar{x}_t$ but the model's own previous prediction $\hat{x}_t$. This creates a critical training--inference mismatch known as \textbf{exposure bias}:

\begin{itemize}
    \item During training the network \emph{never} sees its own prediction errors fed back.
    \item At test time even a small deviation $\hat{x}_t - \bar{x}_t$ is fed back into the recurrence.
    \item Because the model has never practiced correcting such errors, they tend to compound rapidly, often leading to unstable or diverging rollouts after only a few dozen steps.
\end{itemize}

This mismatch is the central motivation for all the variants explored in the remainder of this section. Pure TF optimizes an objective that is easy to minimize but does not prepare the network for the autonomous dynamics it must exhibit after training.

\subsection{Pure Autonomous Observations}

\begin{figure}[htbp]
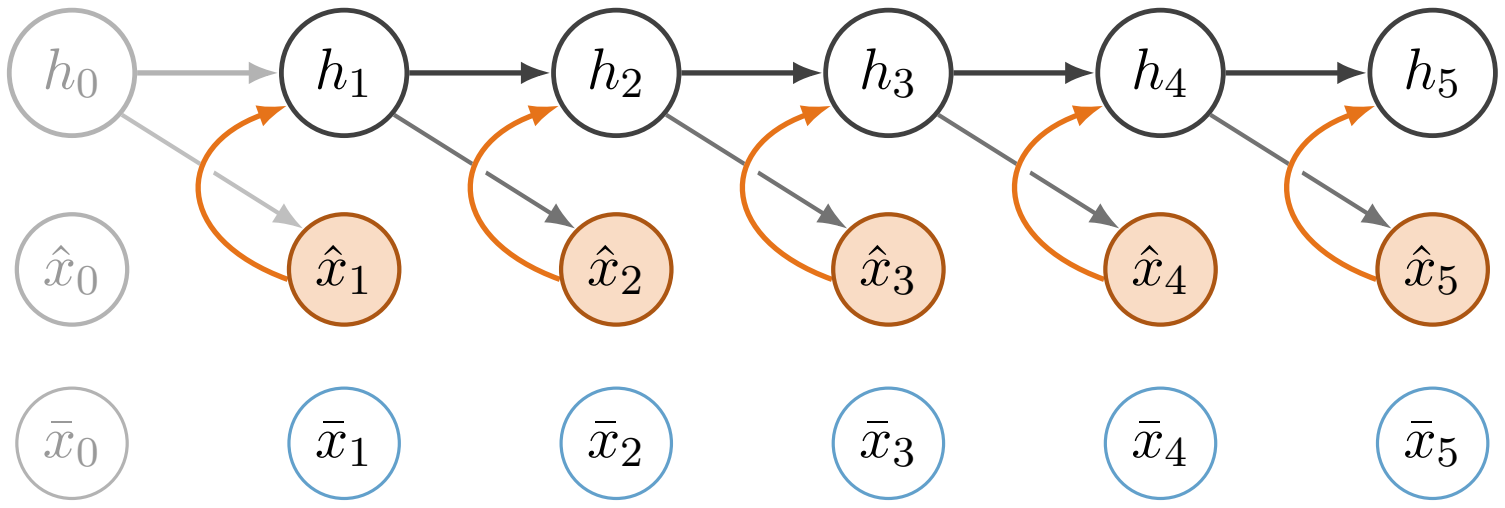

\centering
\rnnpanel{T,F,F,F,F,F}{input:\\ $\tilde x_t=\hat x_t$ at every step}{}
\caption{Pure autonomous driving (schematic). Orange arrows: the model's own prediction $\hat x_t$ is fed back as the next input. The observations (open circles) are not used as inputs and enter only the loss. Layout as in \cref{fig:panel-tf}.}
\label{fig:panel-at}
\end{figure}

In contrast to pure TF, \emph{pure autonomous driving} (also called closed-loop, autoregressive, or free-running mode, and the parallel model in system identification \citep{Narendra1990-ic}) lets the model generate its own inputs at every time step during the forward pass, $\tilde{x}_t = \hat{x}_t$ for all $t$. This setting matches the behavior the model must exhibit after training, when no ground-truth observations are available, and the model must replicate the underlying dynamics of the data-generating process (\cref{fig:panel-at}).

\subsubsection{Definition and Update Equations}

Under pure autonomous driving the network never receives the ground-truth observation $\bar{x}_t$. Instead, the input at each step is the model's own previous prediction:
\begin{equation}
\begin{aligned}
    h_t &= f(h_{t-1}, \hat{x}_t) \\
    \hat{x}_{t+1} &= g(h_{t}).
\end{aligned}
\end{equation}
or, more compactly,
\begin{equation}
    h_t = f\bigl(h_{t-1}, g(h_{t-1})\bigr).
\end{equation}
The training loss remains the same MSE objective as in TF,
\begin{equation}
    \mathcal{L}^{\text{AT}}
    = \frac{1}{T} \sum_{t=1}^{T} \bigl\| g(h_t) - \bar{x}_{t+1} \bigr\|^2,
\end{equation}
but it is now evaluated along the model's self-generated trajectory rather than along the perfect ground-truth trajectory.

\subsubsection{The Core Difficulty: Exposure Bias Revisited}

Although this formulation perfectly aligns with the desired inference-time behavior, it is notoriously hard to optimize from scratch. Because the hidden-state trajectory now depends on the model's own (initially inaccurate) predictions, small parameter updates cause the entire rollout to change. The optimization landscape becomes highly non-stationary, and gradients can explode or vanish rapidly. This is the training-time manifestation of exposure bias: the network must learn stable long-horizon dynamics without ever seeing the ``correct'' inputs that would keep the trajectory on track.

Pure TF avoids these difficulties during training, but leaves the model unprepared for the autonomous regime it will actually encounter at test time. The remainder of this section explores training strategies that bridge the two extremes.

\subsubsection{First-Order Perturbation Analysis}

To quantify how errors accumulate under autonomous driving, we compare the autonomous trajectory $\{h_t\}$ to the pure TF trajectory $\{h_t^{\text{TF}}\}$ (the trajectory obtained when the model is always fed $\bar{x}_t$).

The autonomous state update can be rewritten by expressing the previous state and the input in terms of their deviations from the pure TF trajectory:
\begin{equation}
\begin{aligned}
    h_t &= f\bigl(h_{t-1}^{\text{TF}} + \delta h_{t-1},\; \bar{x}_t + \delta x_t\bigr),
\end{aligned}
\end{equation}
where we introduce the hidden-state deviation \(\delta h_{t-1} \coloneqq h_{t-1} - h_{t-1}^{\text{TF}}\) and the local prediction error (input deviation) \(\delta x_t \coloneqq \hat{x}_t - \bar{x}_t = g(h_{t-1}) - \bar{x}_t\).

Define the deviation at the current step as
\begin{equation}
    \delta h_t \coloneqq h_t - h_t^{\text{TF}}.
\end{equation}

A first-order Taylor expansion of the autonomous update around the pure TF trajectory (i.e., around the point \((h_{t-1}^{\text{TF}}, \bar{x}_t)\)) then yields the approximate linear dynamics of this deviation:
\begin{equation}
\label{eq:delta-h-evolution-at}
    \delta h_t \approx J_{hh}^{(t-1)} \delta h_{t-1} + J_{hx}^{(t)} \cdot \delta x_t,
\end{equation}
where the local Jacobians are evaluated along the TF trajectory:
\begin{align*}
    J_{hh}^{(t-1)} &= \left.\frac{\partial f}{\partial h}\right|_{h_{t-1}^{\text{TF}}, \bar{x}_t}, \\
    J_{hx}^{(t)} &= \left.\frac{\partial f}{\partial x}\right|_{h_{t-1}^{\text{TF}}, \bar{x}_t}.
\end{align*}

Recursively unrolling this linear recurrence gives the cumulative deviation at time $t$:
\begin{equation}
\begin{aligned}
\label{eq:unrolled-delta-h}
    \delta h_t
    &\approx J_{hh}^{(t-1)} \delta h_{t-1} + J_{hx}^{(t)} \cdot \delta x_t \\
    &= J_{hh}^{(t-1)} \left( J_{hh}^{(t-2)} \delta h_{t-2} + J_{hx}^{(t-1)} \cdot \delta x_{t-1} \right) + J_{hx}^{(t)} \cdot \delta x_t \\
    &= J_{hh}^{(t-1)} \left( \dots J_{hh}^{(2)} ( J_{hh}^{(1)} ( J_{hh}^{(0)} \delta h_0 + J_{hx}^{(1)} \cdot \delta x_1 ) + J_{hx}^{(2)} \cdot \delta x_2 ) \dots + J_{hx}^{(t-1)} \cdot \delta x_{t-1} \right) + J_{hx}^{(t)} \cdot \delta x_t \\
    &= \sum_{s=1}^{t} \Biggl( \prod_{k=s+1}^{t} J_{hh}^{(k-1)} \Biggr) J_{hx}^{(s)} \delta x_s\\
\end{aligned}
\end{equation}

\subsubsection{Decomposition of the Autonomous Loss}
\label{sec:decomposition}

\begin{figure}[htbp]
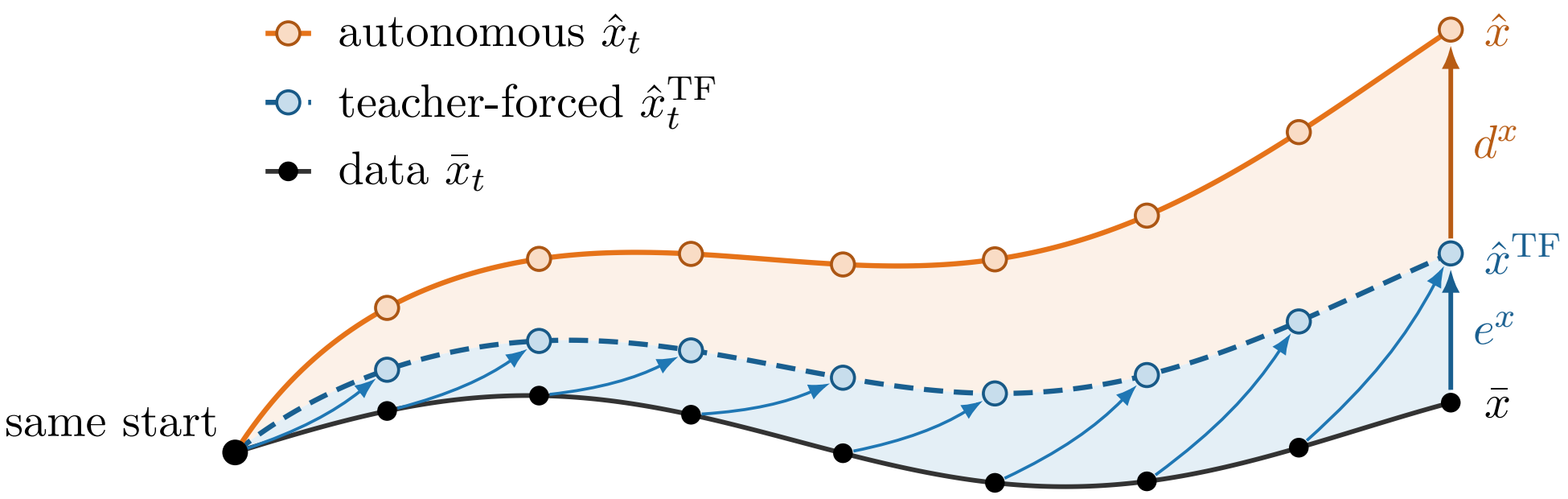

\centering
\identityfig
\caption{Teacher-forced versus autonomous predictions (schematic). From the same start, each teacher-forced prediction $\hat x^{\mathrm{TF}}_t$ (dashed blue) is made from the data at the previous step (thin arrows), whereas the autonomous predictions $\hat x_t$ (solid orange) build on the model's own past outputs. At the final step the total error splits into the base error $e^x$ and the autonomous drift $d^x$.}
\label{fig:identity}
\end{figure}

To understand how these accumulated errors affect the training objective, we decompose the total prediction error at time $t+1$ into two distinct components: the \emph{base error} and the \emph{autonomous drift}.
\begin{equation}
    \hat{x}_{t+1} - \bar{x}_{t+1} = \underbrace{\hat{x}_{t+1} - \hat{x}_{t+1}^{\text{TF}}}_{d^x_{t+1}} + \underbrace{\hat{x}_{t+1}^{\text{TF}} - \bar{x}_{t+1}}_{e^x_{t+1}}
\end{equation}
Here, $e^x_{t+1}$ is the \textbf{base error} (or bias) that would occur even under pure TF; it represents the fundamental limitations of the model's capacity and the inherent noise in the data. The term $d^x_{t+1}$ is the \textbf{autonomous drift}, representing the deviation caused by past errors feeding back into the network. \Cref{fig:identity} illustrates the two components.

\begin{figure}[htbp]
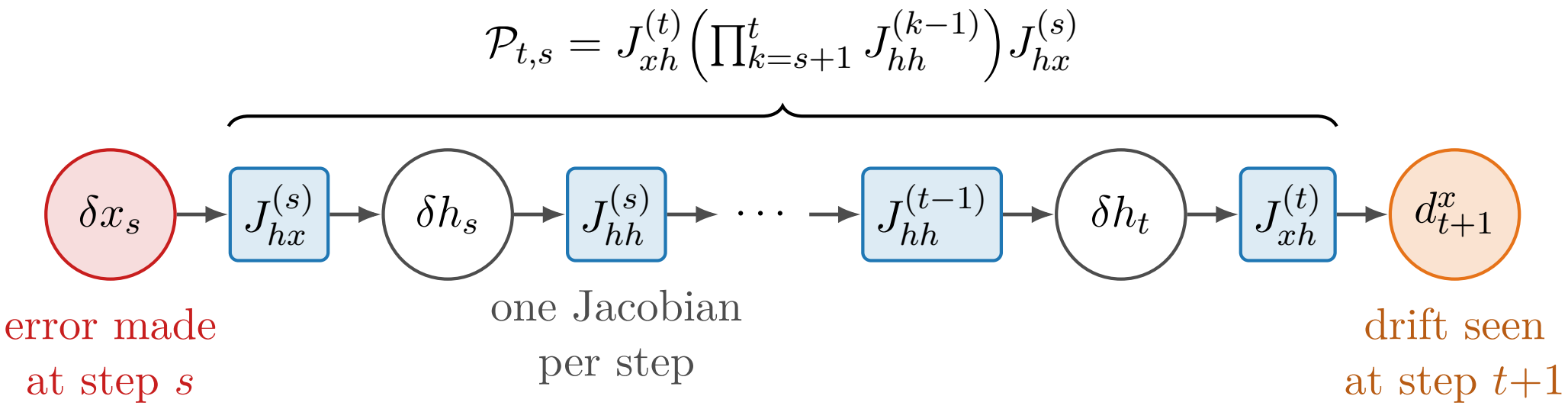

\centering
\jacobianchain
\caption{The error-propagation operator $\mathcal{P}_{t,s}$ as a chain of Jacobians (schematic). A local prediction error $\delta x_s$ enters the hidden state through $J_{hx}^{(s)}$, is propagated by one recurrent Jacobian per step, and is read out by $J_{xh}^{(t)}$ as a contribution to the drift $d^x_{t+1}$.}
\label{fig:jacobian-chain}
\end{figure}

Using the perturbation analysis from \eqref{eq:unrolled-delta-h}, the drift can be linearly approximated by propagating the past local prediction errors through the network dynamics:
\begin{equation}
    d^x_{t+1} = g(h_t) - g(h_t^{\text{TF}}) \approx J_{xh}^{(t)} \delta h_t \approx \sum_{s=1}^{t} \mathcal{P}_{t,s} \delta x_s,
\end{equation}
where $J_{xh}^{(t)} = \left.\frac{\partial g}{\partial h}\right|_{h_t^{\text{TF}}}$ is the output Jacobian, and we define the composite error-propagation operator $\mathcal{P}_{t,s}$ as
\begin{equation}
    \mathcal{P}_{t,s} = J_{xh}^{(t)} \Biggl( \prod_{k=s+1}^{t} J_{hh}^{(k-1)} \Biggr) J_{hx}^{(s)}.
\end{equation}
\Cref{fig:jacobian-chain} depicts $\mathcal{P}_{t,s}$ as this chain of Jacobians.

\paragraph{Order of the approximation.} Throughout, we linearize the drift $d^x_{t+1}$ to first order in the perturbation and keep the squared loss exact. The expected objective is then correct to second order in the perturbation, except for a term $2\,(e^x_{t+1})^\top d^{x,(2)}_{t+1}$, where $d^{x,(2)}_{t+1}$ is the second-order part of the drift (it involves the Hessians of $f$ and $g$). We neglect this term throughout, as \citet{Bishop1995-gc} does near an optimum. It corresponds to the term $\hat Q$ of \citet{Lim2021-nrnn}, the loss gradient times a second-order shift of the hidden state, which they note is not sign-definite and can be made negligible relative to their regularizer for a small step size.

The instantaneous squared loss at time $t+1$ then expands as:
\begin{equation}
\label{eq:at-loss-expansion}
\begin{aligned}
    \ell^{\text{AT}}_{t+1}
    &= \bigl\| d^x_{t+1} + e^x_{t+1} \bigr\|^2 \\
    &= \|e^x_{t+1}\|^2 + 2 (d^x_{t+1})^\top e^x_{t+1} + \|d^x_{t+1}\|^2.
\end{aligned}
\end{equation}

This decomposition is highly revealing. The first term is the standard TF loss. The second is a cross term reflecting the correlation between the drift and the base error. The third term, $\|d^x_{t+1}\|^2$, is a variance-like penalty driven by the accumulated Jacobian products $\mathcal{P}_{t,s}$. If the spectral radius of the Jacobians exceeds one, this third term explodes exponentially, causing the characteristic instability of autonomous rollouts. This direct link between the loss decomposition and the Jacobians motivates the unified regularizer perspective.

\subsection{A Unified Regularizer Perspective}

Having established the two extremes (i.e., pure TF (easy to train but suffers exposure bias) and pure autonomous driving (matches inference but hard to optimize)), we now introduce the central conceptual insight of this paper.

All TF variants explored in the remainder of this section can be understood, through the lens developed below, as implicitly augmenting the pure TF loss with an additional data-dependent quadratic regularizer $  R  $ that penalizes the propagation of prediction errors through the recurrent dynamics. The same perspective is a natural extension of the classic analysis of \citet{Bishop1995-gc}, which showed that adding Gaussian noise to inputs during training is mathematically equivalent (via Taylor expansion) to adding a quadratic penalty on the sensitivity of the model output to those inputs.In expectation over the injected stochastic perturbations, the training objective under any of these methods therefore takes the approximate form
\begin{equation}
    \label{eq:general-expected-loss}
    \mathbb{E}_{\text{pert}}\left[\mathcal{L}\right]
    \approx \mathcal{L}^{\text{TF}} + R,
\end{equation}
where $R$ has the general structure
\begin{equation}
    \label{eq:general-regularizer}
    R \approx \sum_{t} \sum_{s \leq t} w_{t,s} \bigl\| \mathcal{P}_{t,s} \cdot (\text{prediction mismatch at step } s) \bigr\|^2.
\end{equation}
Here $w_{t,s} \geq 0$ is a weighting factor that depends on the specific forcing strategy (e.g., noise variance, autonomous probability, or interpolation parameter), and $\mathcal{P}_{t,s}$ is the composite error-propagation operator built from the local Jacobians evaluated along the pure TF trajectory.

Minimizing this regularizer $R$ forces the product of Jacobians to become contractive along the TF trajectory. This damps error amplification and yields stable long-horizon autonomous rollouts, without any architecture-specific modification. The contraction is along the TF trajectory under the given input, which is not the same as stability of the autonomous model's attractor (\cref{sec:nf-interpretation}).

In the following subsections we derive this regularizer perspective explicitly, beginning with the mathematically simplest case of noise forcing (the direct descendant of Bishop's formulation \citep{Bishop1995-gc}) and then generalizing the same logic to SS, interpolated forcing, and finally OTF. This unified view offers a common mathematical lens through which the various teacher-forcing heuristics can be understood. It also indicates why a method that automatically concentrates full-strength regularization inside data gaps is a natural candidate for dynamical system reconstruction from sparse observations; whether this property confers practical advantages remains an empirical question.

\subsection{Noise Forcing of Observations (Bishop-inspired baseline)}
The simplest and most direct way to introduce the regularizer perspective is through \emph{noise forcing}, which is essentially the extension of the classic idea of \citet{Bishop1995-gc} to recurrent networks. In Bishop's original work on feed-forward networks, adding independent Gaussian noise $\xi$ to the input $x$ (i.e., training on $y = x + \xi$) and performing a Taylor expansion of the loss to second order in the noise around the clean input leads to an implicit quadratic regularizer on the model's sensitivity to input perturbations. The same mechanism applies here to RNNs, and for noise forcing the result below is known: it recovers the open-loop input-noise penalty of \citet{Wikner2024-lmnt} (up to their fixed reservoir and finite window), and is the input-noise counterpart of the hidden-state result of \citet{Lim2021-nrnn}; see Related Work.

\subsubsection{Definition}
\begin{figure}[htbp]
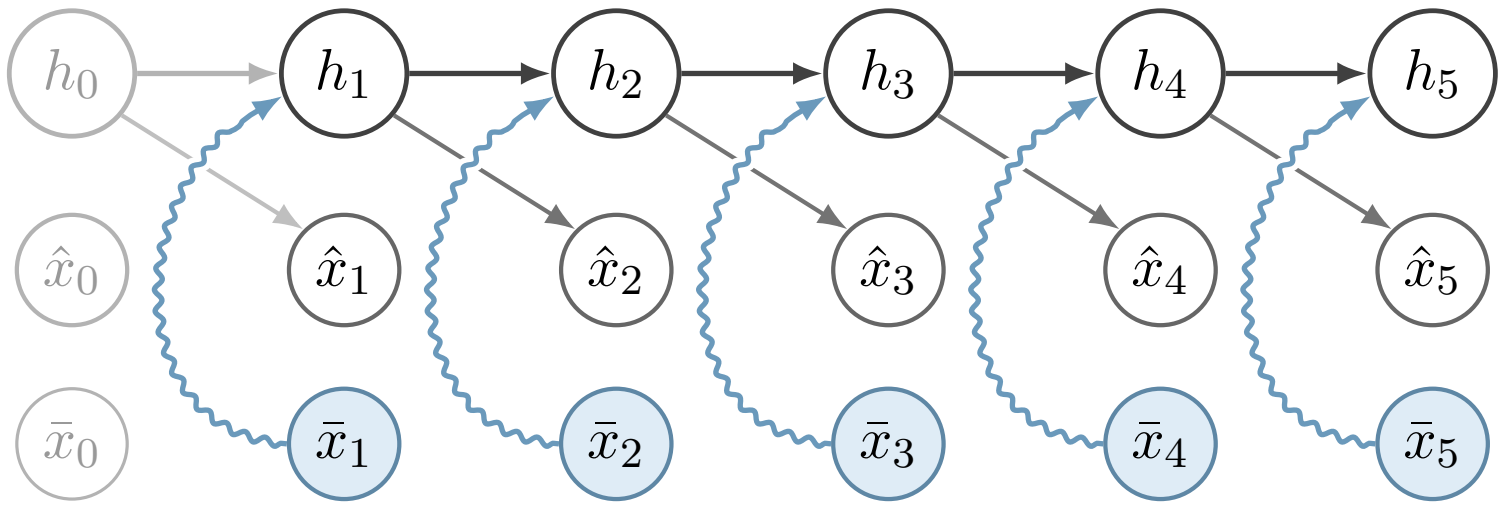

\centering
\rnnpanel{T,N,N,N,N,N}{input:\\ $\tilde x_t=\bar x_t+\xi_t$}{}
\caption{Noise forcing (schematic). The ground-truth observation is fed in with additive Gaussian noise $\xi_t$ (wavy arrows). Layout as in \cref{fig:panel-tf}.}
\label{fig:panel-nf}
\end{figure}

In noise forcing, we replace the ground-truth input $\bar{x}_t$ at each time step with a noisy version:
\begin{equation}
    \tilde{x}_t = \bar{x}_t + \xi_t, \qquad \xi_t \sim \mathcal{N}(0, \sigma_t^2 I).
\end{equation}
This is illustrated in \cref{fig:panel-nf}.

\subsubsection{Perturbation Analysis}
We compare the noisy trajectory to the pure TF trajectory. Let $\delta h_t = h_t - h_t^{\text{TF}}$ be the hidden-state deviation, as already defined in the autonomous case in \eqref{eq:delta-h-evolution-at}. Using that notation, a first-order Taylor expansion around the TF trajectory yields:
\begin{equation}
\label{eq:nf-delta-h-evolution}
    \delta h_t \approx J_{hh}^{(t-1)} \delta h_{t-1} + J_{hx}^{(t)} \xi_t.
\end{equation}
Unrolling this recurrence, we find that the deviation is the sum of past injected noises propagated through the Jacobians. The resulting prediction drift is:
\begin{equation}
\label{eq:observe-noise-forcing-deviation}
    d^x_{t+1}
    = g(h_t) - g(h_t^{\text{TF}})
    \approx J_{xh}^{(t)} \delta h_t \approx \sum_{s=1}^{t} \mathcal{P}_{t,s} \xi_s.
\end{equation}

\subsubsection{Expected Loss and Regularizer Derivation}
The instantaneous squared error under noise forcing expands identically to the autonomous case:
\begin{equation}
\label{eq:nf-loss-expansion}
    \ell^{\text{NF}}_{t+1}
    = \bigl\| d^x_{t+1} + e^x_{t+1} \bigr\|^2
    = \|e^x_{t+1}\|^2
    + 2\, (d^x_{t+1})^\top e^x_{t+1}
    + \|d^x_{t+1}\|^2.
\end{equation}

Taking the expectation over the independent zero-mean Gaussian noise $\xi_s$ (i.e., $\mathbb{E}_{\xi}[\xi_s] = 0$ and $\mathbb{E}_{\xi}[\xi_s \xi_r^\top] = \sigma_s^2 I\,\delta_{sr}$), we can evaluate each term. Because the base error $e^x_{t+1} = \hat{x}_{t+1}^{\text{TF}} - \bar{x}_{t+1}$ is deterministic with respect to the injected noise, the expectation of the cross term vanishes at the linear order used for the drift:
\begin{equation}
    \mathbb{E}_{\xi}\bigl[(d^x_{t+1})^\top e^x_{t+1}\bigr]
    = \mathbb{E}_{\xi}\bigl[d^x_{t+1}\bigr]^\top e^x_{t+1}
    \approx \Biggl( \sum_{s=1}^{t} \mathcal{P}_{t,s} \mathbb{E}_{\xi}[\xi_s] \Biggr)^\top e^x_{t+1}
    = 0.
\end{equation}
The second-order part of the drift has a nonzero mean of order $\sigma^2$; it would contribute a cross term with $e^x_{t+1}$ of the same order as the regularizer below. This is the term $e^\top d^{(2)}$ that we neglect throughout (\cref{sec:decomposition}), as \citet{Bishop1995-gc} does near an optimum; the same term appears as $\hat Q$ in \citet{Lim2021-nrnn}.

For the quadratic term, substituting the linear approximation of the drift and using the independence of the noise at different time steps, all cross-time products vanish, leaving only the diagonal terms:
\begin{equation}
    \mathbb{E}_{\xi}\bigl[\|d^x_{t+1}\|^2\bigr]
    \approx \mathbb{E}_{\xi}\Biggl[ \Bigl\| \sum_{s=1}^{t} \mathcal{P}_{t,s} \xi_s \Bigr\|^2 \Biggr]
    = \sum_{s=1}^{t} \mathbb{E}_{\xi}\bigl[ \xi_s^\top \mathcal{P}_{t,s}^\top \mathcal{P}_{t,s} \xi_s \bigr]
    = \sigma^2 \sum_{s=1}^{t} \bigl\| \mathcal{P}_{t,s} \bigr\|_F^2.
\end{equation}
Here $\|\cdot\|_F$ is the Frobenius norm, because $\mathbb{E}_{\xi}[\xi_s^\top \mathcal{P}_{t,s}^\top \mathcal{P}_{t,s} \xi_s] = \sigma^2 \operatorname{tr}(\mathcal{P}_{t,s}^\top \mathcal{P}_{t,s}) = \sigma^2 \|\mathcal{P}_{t,s}\|_F^2$ for $\xi_s \sim \mathcal{N}(0, \sigma^2 I)$ (for a step-dependent noise level, $\sigma^2$ is replaced by $\sigma_s^2$ inside the sum).

Averaging over the sequence length $T$ yields the final expected loss:
\begin{equation}
    \mathbb{E}_{\xi}\left[\mathcal{L}^{\text{NF}}\right]
    \approx \mathcal{L}^{\text{TF}} + \underbrace{\sigma^2 \sum_{t=1}^{T} \frac{1}{T} \sum_{s \leq t} \bigl\| \mathcal{P}_{t,s} \bigr\|_F^2}_{\text{regularizer}}
\end{equation}
This gives the explicit regularizer $R^{\text{NF}} = \sigma^2 \sum_{t} \sum_{s \leq t} \bigl\| \mathcal{P}_{t,s} \bigr\|_F^2$.

\subsubsection{Interpretation}
\label{sec:nf-interpretation}

The term $R^{\text{NF}}$ is a clean variance-like penalty that depends only on the \emph{sensitivity} of the output to past input perturbations (i.e., on the norm of the propagated Jacobians), not on the sign or magnitude of the current prediction error. Minimizing $R^{\text{NF}}$ therefore explicitly encourages contractive dynamics ($\prod J_{hh} \approx 0$) along the TF trajectory. This may be viewed as a primary mechanism that helps prevent error explosion during autonomous rollouts. The contraction here is along the TF trajectory, with the input given by the data, i.e.\ input-driven trajectory contraction. \citet[Theorem~3]{Lim2021-nrnn} prove a statement of this kind for noisy RNNs, bounding the exponential decay of the gap between two hidden trajectories driven by the same input; it is not stability of an autonomous model that feeds on its own outputs, and \citet{Wikner2024-lmnt} point out that reading closed-loop stability off the open-loop penalty is only heuristic.
Because the derivation follows Bishop's original logic almost verbatim (an expansion to second order in the perturbation, with the term $e^\top d^{(2)}$ neglected, leading to a quadratic penalty on input sensitivity), noise forcing serves as the mathematical foundation for all subsequent variants in this section.

\subsection{Probabilistic Teacher Forcing of Observations (a.k.a.~Scheduled Sampling)}

After seeing how adding unstructured Gaussian noise implicitly adds a clean regularizer, we now turn to a more structured and prediction-dependent form of perturbation: probabilistic TF (also called SS \citep{Bengio2015-sz}). This method, introduced by \citet{Bengio2015-sz}, randomly switches between feeding the ground-truth observation and the model's own prediction. It serves as a natural bridge between pure noise forcing and the more sophisticated strategies that follow.

\subsubsection{Definition}
\begin{figure}[htbp]
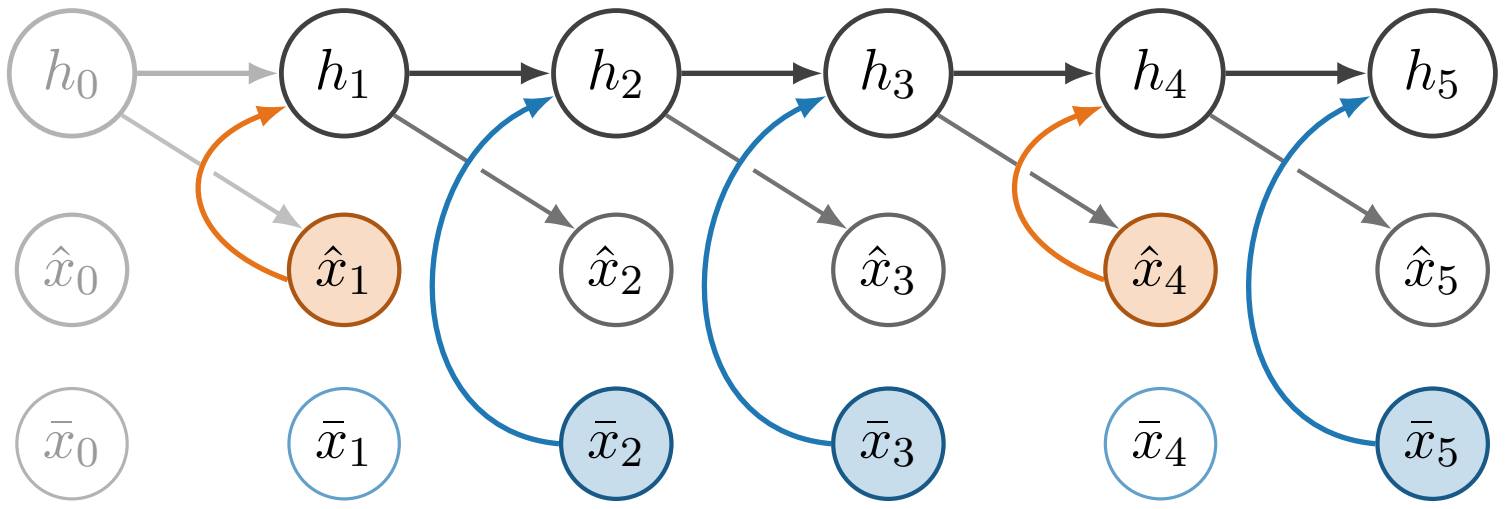

\centering
\rnnpanel{T,F,T,T,F,T}{input:\\ $\tilde x_t=\bar x_t$ w.p.\ $1-p_t$,\\ $\tilde x_t=\hat x_t$ w.p.\ $p_t$}{}
\caption{Scheduled sampling (schematic, one random draw of the switches). At each step the input is either the ground truth (blue arrows), with probability $1-p_t$, or the model's own prediction (orange arrows), with probability $p_t$. Layout as in \cref{fig:panel-tf}.}
\label{fig:panel-ss}
\end{figure}

At each time step $t$, the input to the network is chosen probabilistically:
\begin{equation}
    \tilde{x}_t =
    \begin{cases}
        \bar{x}_t & \text{with probability } 1-p_t \\
        g(h_{t-1}) & \text{with probability } p_t
    \end{cases}
\end{equation}
Equivalently, the perturbation injected at step $t$ is $\xi_t = q_t \cdot (\hat{x}_t^{\text{SS}} - \bar{x}_t)$, where $q_t \sim \text{Bernoulli}(p_t)$. \Cref{fig:panel-ss} shows one random draw of the switches.

\subsubsection{Perturbation Analysis}
The first-order expansion of the hidden state deviation follows the exact same form as noise forcing: $\delta h_t \approx J_{hh}^{(t-1)} \delta h_{t-1} + J_{hx}^{(t)} \xi_t$. The drift $d^x_{t+1}$ is therefore approximated by:
\begin{equation}
    d^x_{t+1} \approx \sum_{s=1}^t \mathcal{P}_{t,s} \xi_s = \sum_{s=1}^t \mathcal{P}_{t,s} \bigl( q_s (\hat{x}_s - \bar{x}_s) \bigr).
\end{equation}

\subsubsection{Expected Loss and Regularizer Derivation}
The expansion of the squared norm gives the identical three-term decomposition:
\begin{equation}
    \ell^{\text{SS}}_{t+1}
    = \|e^x_{t+1}\|^2
    + 2\, (d^x_{t+1})^\top e^x_{t+1}
    + \|d^x_{t+1}\|^2.
\end{equation}

Taking the expectation over the Bernoulli switches $q_s$ (with $\mathbb{E}_{q}[q_s]=p_s$ and $q_s^2=q_s$), the expected instantaneous loss becomes:
\begin{equation}
    \mathbb{E}_{q}\bigl[\ell^{\text{SS}}_{t+1}\bigr]
    = \|e^x_{t+1}\|^2
    + \mathbb{E}_{q}\bigl[\|d^x_{t+1}\|^2\bigr]
    + 2\,\mathbb{E}_{q}\bigl[(d^x_{t+1})^\top e^x_{t+1}\bigr].
\end{equation}

Substituting the approximation for $d^x_{t+1}$ and expanding the quadratic form produces both diagonal and cross terms:
\begin{equation}
\label{eq:ss-quadratic-expansion}
    \mathbb{E}_{q}\bigl[\|d^x_{t+1}\|^2\bigr]
    \approx \sum_{s=1}^{t} p_s \bigl\| \mathcal{P}_{t,s} (\hat{x}_s - \bar{x}_s) \bigr\|^2
    + 2\sum_{1\leq s < r \leq t} p_s p_r \Bigl( \mathcal{P}_{t,s} (\hat{x}_s - \bar{x}_s) \Bigr)^\top
        \Bigl( \mathcal{P}_{t,r} (\hat{x}_r - \bar{x}_r) \Bigr).
\end{equation}

Because $p_s$ and $p_r$ are typically small (especially early in training), the cross terms involving $p_s p_r$ are of second order $O(p^2)$ and are dropped as higher order. The expected cross term with the base error is different: $2\,\mathbb{E}_{q}\bigl[(d^x_{t+1})^\top e^x_{t+1}\bigr] = 2\sum_{s=1}^{t} p_s \bigl(\mathcal{P}_{t,s}(\hat{x}_s - \bar{x}_s)\bigr)^\top e^x_{t+1}$ is of order $O(p)$, the same order as the regularizer $R^{\text{SS}}$ below, so it cannot be dropped by a small-$p$ argument. We drop it as an explicit assumption and discuss its possible effect in \cref{sec:consequences-cross-term}, as for the other variants. Averaging over the sequence length $T$, and dropping the $O(p^2)$ terms and (by assumption) the cross term with $e^x_{t+1}$, yields the final expected loss:
\begin{equation}
    \mathbb{E}_{q}\left[\mathcal{L}^{\text{SS}}\right]
    = \frac{1}{T} \sum_{t=1}^{T} \mathbb{E}_{q}\bigl[\ell^{\text{SS}}_{t+1}\bigr]
    \approx \mathcal{L}^{\text{TF}} + \underbrace{\sum_{t=1}^{T} \frac{1}{T} \sum_{s \leq t} p_s \bigl\| \mathcal{P}_{t,s} (\hat{x}_s - \bar{x}_s) \bigr\|^2}_{\text{regularizer}}
\end{equation}
This gives the explicit regularizer $R^{\text{SS}} = \sum_{t} \sum_{s \leq t} p_s \bigl\| \mathcal{P}_{t,s} (\hat{x}_s - \bar{x}_s) \bigr\|^2$.

\subsubsection{Interpretation}

The quadratic diagonal term in $R^{\text{SS}}$ is again a variance-like penalty on propagated prediction errors. Because it is always non-negative and independent of the sign of the local error, minimizing it forces the Jacobian products to become contractive regardless of whether the current error ``helps'' or ``hurts'' the base TF error. The extra $O(p^2)$ cross-time terms (which appear only in the SS case) arise because the perturbation $\xi_s$ is \emph{correlated} with the model's own prediction error; they vanish in the noise-forcing case because the noise is zero-mean and independent. For small $p$ they are negligible, so the leading behavior is the same stabilizing regularizer we saw with noise forcing. SS therefore inherits the same contractive-dynamics benefit while also gradually exposing the model to its own predictions.

\subsection{Interpolated Teacher Forcing of Observations}
An alternative to probabilistic switching is to blend the autonomous prediction and the ground-truth observation continuously. This observation-space interpolation approach is fundamentally equivalent to the method originally proposed by \citet{Doya1992-wd} for training continuous-time RNNs. Note that while GTF by \citet{Hess2023-wn} also utilizes a similar interpolation strategy, it operates directly on the latent hidden variables (as we will discuss in the next section) rather than the observations.

\subsubsection{Definition}
\begin{figure}[htbp]
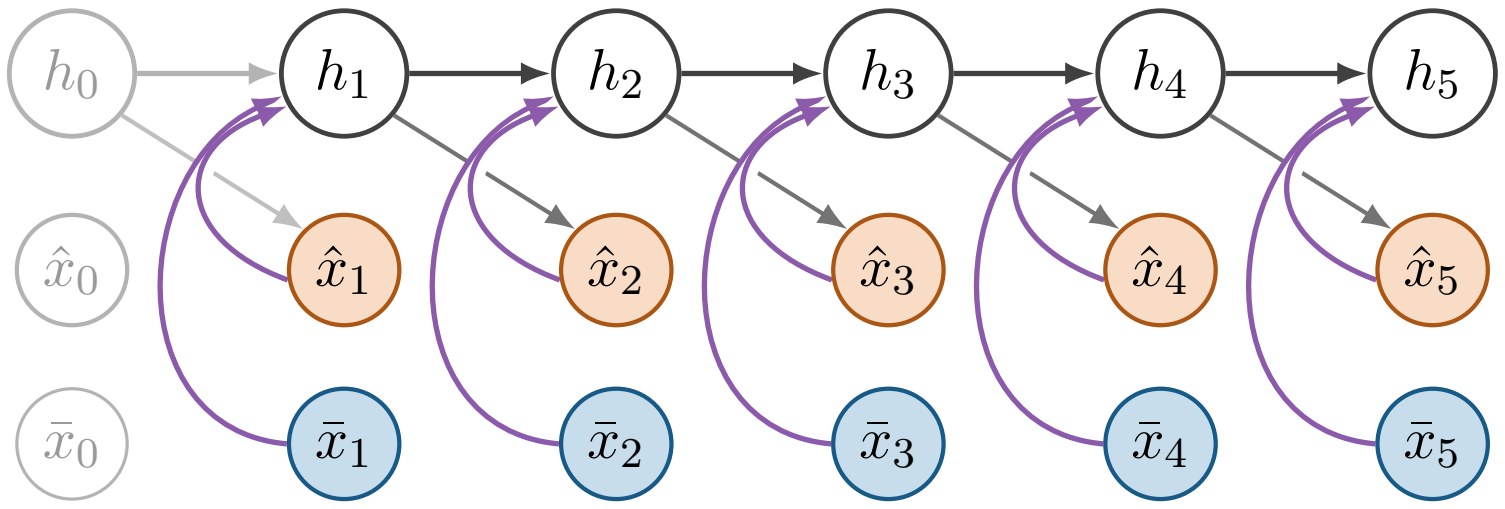

\centering
\rnnpanel{T,B,B,B,B,B}{input:\\ $\tilde x_t=(1-\alpha_t)\bar x_t+\alpha_t\hat x_t$}{}
\caption{Interpolated forcing of observations (schematic). Both the observation and the model's own prediction contribute to the input (purple arrows), mixed with weight $\alpha_t$. Layout as in \cref{fig:panel-tf}.}
\label{fig:panel-interp}
\end{figure}

The input at each time step is a convex combination of the ground-truth observation and the model's own prediction:
\begin{equation}
    \tilde{x}_t = (1-\alpha_t)\bar{x}_t + \alpha_t \, \hat{x}_t = \bar{x}_t + \alpha_t (\hat{x}_t - \bar{x}_t),
\end{equation}
where $\alpha_t \in [0,1]$ is the mixing parameter at step $t$ (a constant $\alpha_t \equiv \alpha$ is the original formulation) and $\delta x_t = \hat{x}_t - \bar{x}_t$ is the local prediction error. This deterministic feedback process continuously blends the autonomous predictions back into the recurrence (\cref{fig:panel-interp}).

\subsubsection{Perturbation Analysis}
Following the first-order Taylor expansion, the input deviation at step $s$ is $\tilde{x}_s - \bar{x}_s = \alpha_s \delta x_s$, where $\delta x_s$ is the full prediction error. The hidden-state deviation therefore obeys $\delta h_t \approx J_{hh}^{(t-1)} \delta h_{t-1} + \alpha_t J_{hx}^{(t)} \delta x_t$, the recursion of the autonomous case with $\delta x_t$ replaced by $\alpha_t \delta x_t$. The Jacobians are still those of the TF trajectory, so the propagation of an error injected at step $s$ is already contained in $\mathcal{P}_{t,s}$ and produces no further factor of $\alpha$ per step. The accumulated drift $d^x_{t+1}$ is therefore approximated by:
\begin{equation}
    d^x_{t+1} \approx \sum_{s=1}^t \alpha_s \mathcal{P}_{t,s} \delta x_s = \sum_{s=1}^t \alpha_s \mathcal{P}_{t,s} (\hat{x}_s - \bar{x}_s).
\end{equation}
For a constant $\alpha_s \equiv \alpha$ this is Doya's weak teacher forcing, and the weight on the error injected at step $s$ is $\alpha^2$. The factors $\alpha^{t-s}$ do not appear here because the mixing acts on the input only: the recurrent Jacobians $J_{hh}$ are unchanged. In latent-space GTF the mixing acts on the hidden state and scales $J_{hh}$ itself at every step, which gives factors of the form $\alpha^{t-s}$ (\cref{sec:latent-interpolated-teacher-forcing}). A step-dependent $\alpha_s$ also covers schedules over time steps within a sequence. Adaptive GTF (aGTF) \citep{Hess2023-wn} instead changes $\alpha$ across training iterations, with a single value per batch, so each iteration falls under the constant-$\alpha$ case.

\subsubsection{Loss Decomposition and Regularizer Derivation}
Since the process is deterministic, the expected loss is simply the loss itself. The instantaneous squared error expands identically to the previous variants:
\begin{equation}
    \ell^{\text{Interp}}_{t+1}
    = \|e^x_{t+1}\|^2
    + 2\, (d^x_{t+1})^\top e^x_{t+1}
    + \|d^x_{t+1}\|^2.
\end{equation}

Substituting the drift approximation into the quadratic term yields:
\begin{equation}
    \|d^x_{t+1}\|^2 \approx \Bigl\| \sum_{s=1}^t \alpha_s \mathcal{P}_{t,s} (\hat{x}_s - \bar{x}_s) \Bigr\|^2.
\end{equation}

Expanding this squared norm produces both diagonal terms and cross-time cross terms. To isolate the primary variance-like penalty on the propagated errors, we retain the leading-order diagonal components. Averaging over the sequence length $T$ gives the total loss decomposition:
\begin{equation}
    \mathcal{L}^{\text{Interp}} \approx \mathcal{L}^{\text{TF}} + \underbrace{ \sum_{t=1}^{T} \frac{1}{T} \sum_{s \leq t} \alpha_s^2 \bigl\| \mathcal{P}_{t,s} (\hat{x}_s - \bar{x}_s) \bigr\|^2 }_{\text{regularizer}}.
\end{equation}
This gives the explicit regularizer $R^{\text{Interp}} = \sum_{t} \sum_{s \leq t} \alpha_s^2 \bigl\| \mathcal{P}_{t,s} (\hat{x}_s - \bar{x}_s) \bigr\|^2$, with weight $w_{t,s} = \alpha_s^2$ set by the mixing strength at the step where the error is injected.

\subsubsection{Interpretation}

The weighting factor $\alpha_s^2$ penalizes the error injected at step $s$ more strongly where the mixing strength is larger; how an error decays or grows on its way to step $t$ is carried by $\mathcal{P}_{t,s}$ itself. This smoothly interpolates between pure TF ($\alpha_s \equiv 0$, $R=0$) and pure autonomous driving ($\alpha_s \equiv 1$, weight one, full-strength regularizer), and for a constant $\alpha$ all weights equal $\alpha^2$. Minimizing $R^{\text{Interp}}$ again forces the Jacobians to become contractive, damping error amplification in the same way as noise forcing and SS. Because the derivation follows the identical Taylor-expansion logic, all three methods (noise, probabilistic, and interpolated) share the same underlying mechanism for overcoming exposure bias.

\subsection{Opportunistic Teacher Forcing (OTF)}

All the previous variants assume a complete sequence of observations. In many real-world applications, however, data are sparse or contain gaps (i.e., some time steps have no ground-truth observation). OTF is designed precisely for this setting. As defined here, OTF acts in observation space, like the other variants of this section; the analogous rule for latent states is treated in \cref{sec:latent-variables}. It lets the model evolve its hidden state autonomously during missing-data gaps while still training only on the available observations. This turns gaps into natural ``pure autonomous'' blocks where the regularizer $R$ acts at full strength, without ever introducing artificial or punitive error signals from imputed values.

\subsubsection{Definition}
\begin{figure}[htbp]
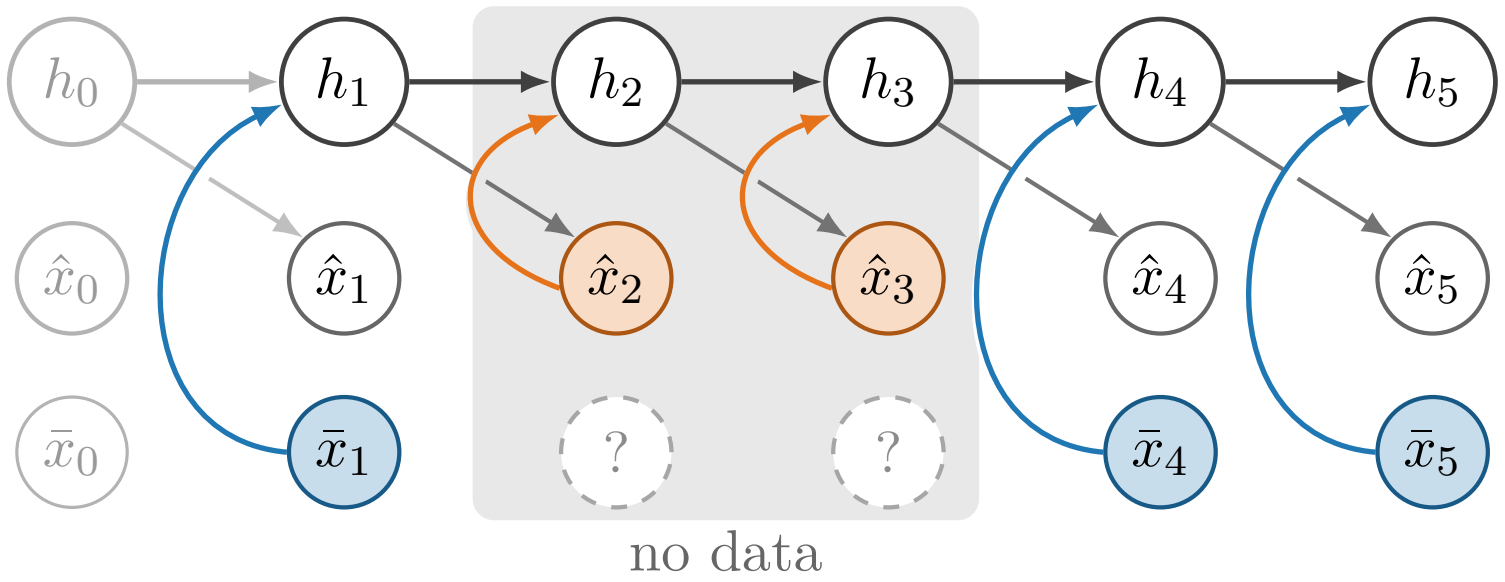

\centering
\rnnpanel{T,T,M,M,T,T}{input:\\ $\tilde x_t=\bar x_t$ if observed,\\ $\tilde x_t=\hat x_t$ in gaps}{\rnngap{3}{4}}
\caption{Opportunistic teacher forcing (schematic). Inside a data gap (grey band, dashed circles), the model's own prediction is fed back and no loss is evaluated; at observed steps the ground truth is fed in. Observed steps are drawn with pure TF; in hybrids such as OTF+SS they follow the rule of the hybrid. Layout as in \cref{fig:panel-tf}.}
\label{fig:panel-otf}
\end{figure}

OTF modifies the loss function with a binary mask $\bm{m}_t\in\{0,1\}$. During gaps ($\bm{m}_t=0$), the hidden state evolves purely autonomously, and no gradient is back-propagated from those steps. The masked loss is defined as:
\begin{equation}
    \mathcal{L}^{\text{OTF}} = \frac{\sum_{t=1}^{T} \bm{m}_t \bigl\| \hat{x}_{t+1} - \bar{x}_{t+1} \bigr\|^2}{\sum_{t=1}^{T} \bm{m}_t}.
\end{equation}
The input is the ground truth wherever it exists and the model's own prediction inside missing gaps,
\begin{equation}
    \tilde{x}_t =
    \begin{cases}
        \bar{x}_t & \text{if } \bar{x}_t \text{ is observed},\\
        \hat{x}_t & \text{otherwise (inside a missing gap)}.
    \end{cases}
\end{equation}
The resulting input pattern is illustrated in \cref{fig:panel-otf}.

\subsubsection{Perturbation Analysis During Gaps}
When a data point is observed ($\bm{m}_t=1$), the instantaneous squared error decomposes as before:
\begin{equation}
    \ell^{\text{OTF}}_{t+1}
    = \|e^x_{t+1}\|^2
    + 2\,(d^x_{t+1})^\top e^x_{t+1}
    + \|d^x_{t+1}\|^2.
\end{equation}

Crucially, the drift $d^x_{t+1}$ accumulates all perturbations generated during the preceding gap. Inside a gap of length $K$ (where $\bm{m}_s = 0$ for $s \in [t-K+1, t]$), the model operates in pure autonomous mode. This means the effective perturbation at each step is the full prediction error $\delta x_s = \hat{x}_s - \bar{x}_s$. Thus, the drift at the next observed point is approximated by propagating these full-strength errors:
\begin{equation}
    d^x_{t+1} \approx \sum_{s=t-K+1}^{t} \mathcal{P}_{t,s} (\hat{x}_s - \bar{x}_s).
\end{equation}

\paragraph{Validity of the expansion.} Unlike noise forcing, the perturbations inside a gap are not small by construction: $\delta x_s$ is the model's full prediction error, and it is fed back through the recurrence. The first-order Taylor expansion used above therefore requires (i) $f$ and $g$ to be twice continuously differentiable along the TF trajectory, and (ii) the accumulated deviation $\delta h_s$ to stay small throughout the gap, which holds when local errors are small and the gap is short relative to the time scale on which the products $\prod J_{hh}$ amplify perturbations (for chaotic dynamics, short relative to the inverse of the largest Lyapunov exponent). The neglected terms are of second order in $\delta h$; in the loss we keep the square exact, as in the Setup (\cref{sec:decomposition}), and drop only the term $e^\top d^{(2)}$, which involves the Hessians of $f$ and $g$ (hence (i)).
Note also that $\bar{x}_s$ is not observed inside a gap, so $\delta x_s$ and the TF trajectory through the gap are defined with respect to the unobserved ground truth; the resulting expressions are analysis devices rather than computable quantities. Finally, we keep only the most recent gap: feeding $\bar{x}_t$ at observed steps resets the input but not the hidden state, so errors injected in earlier gaps also propagate to $d^x_{t+1}$, attenuated by the Jacobian products over the intervening observed segment.

\subsubsection{Loss Decomposition and Regularizer Derivation}
Substituting this drift into the quadratic term gives the variance penalty accumulated over the gap:
\begin{equation}
    \|d^x_{t+1}\|^2 \approx \Bigl\| \sum_{s=t-K+1}^{t} \mathcal{P}_{t,s} (\hat{x}_s - \bar{x}_s) \Bigr\|^2.
\end{equation}

Unlike in noise forcing and SS, there is no randomness to average over here: the mask $\bm{m}_t$ is fixed by the data, and the $\delta x_s$ are the model's own errors rather than zero-mean independent perturbations. Expanding the square therefore produces off-diagonal terms $(\mathcal{P}_{t,s}\delta x_s)^\top(\mathcal{P}_{t,s'}\delta x_{s'})$, $s\neq s'$, which do not vanish in expectation, and the diagonal terms cannot simply be isolated. The following bound holds without any assumption on these correlations.

\begin{proposition}[Gap bound]
\label{prop:otf-bound}
Let $\bm{m}_s=0$ for $s\in\{t-K+1,\dots,t\}$ and let $v_s \coloneqq \mathcal{P}_{t,s}(\hat{x}_s-\bar{x}_s)$. Then
\begin{equation}
\label{eq:otf-cs-bound}
    \Bigl\| \sum_{s=t-K+1}^{t} v_s \Bigr\|^2 \;\le\; K \sum_{s=t-K+1}^{t} \bigl\| v_s \bigr\|^2 ,
\end{equation}
with equality if and only if all $v_s$ are equal.
\end{proposition}
\begin{proof}
By the triangle inequality and the Cauchy--Schwarz inequality in $\mathbb{R}^K$,
$\bigl\|\sum_{s} v_s\bigr\| \le \sum_{s} \|v_s\| \le \sqrt{K}\,\bigl(\sum_{s}\|v_s\|^2\bigr)^{1/2}$. Squaring gives \eqref{eq:otf-cs-bound}. Equality in the first step requires the nonzero $v_s$ to be positively collinear, and in the second step requires all $\|v_s\|$ to be equal.
\end{proof}

Consequently, to first order, the quadratic drift term of the OTF loss at observed steps is bounded by $K_{\max}$ times the diagonal penalty, where $K_{\max}$ is the length of the longest gap:
\begin{equation}
\label{eq:otf-upper-bound}
    \frac{1}{\sum \bm{m}_t} \sum_{t:\bm{m}_t=1} \|d^x_{t+1}\|^2
    \;\lesssim\; K_{\max}\, \frac{1}{\sum \bm{m}_t} \sum_{t:\bm{m}_t=1} \sum_{\text{gap } s \leq t} \bigl\| \mathcal{P}_{t,s} (\hat{x}_s - \bar{x}_s) \bigr\|^2 ,
\end{equation}
where $\lesssim$ indicates that second-order terms in $\delta h$ are neglected. The diagonal sum on the right is therefore a rigorous (first-order) upper bound on the quadratic penalty up to the factor $K_{\max}$, but in general not a lower bound, since negative off-diagonal terms can make the left-hand side smaller.

If, in addition, the propagated errors within a gap are approximately uncorrelated, $\sum_{s\neq s'} v_s^\top v_{s'} \approx 0$ (an assumption, not a consequence of the masking), and the cross term $2(d^x_{t+1})^\top e^x_{t+1}$ is set aside (it is discussed in \cref{sec:consequences-cross-term}), we obtain the diagonal approximation with a full-strength penalty for every step inside the gap. Because the mask $\bm{m}_t$ ensures we only evaluate the loss at observed points, the loss then simplifies to the sum of the TF loss at observed points plus the accumulated regularizer from the gaps:
\begin{equation}
    \mathcal{L}^{\text{OTF}} \approx \mathcal{L}^{\text{TF}}_{\text{observed}} + \underbrace{ \frac{1}{\sum \bm{m}_t} \sum_{t:\bm{m}_t=1} \sum_{\text{gap } s \leq t} \bigl\| \mathcal{P}_{t,s} (\hat{x}_s - \bar{x}_s) \bigr\|^2 }_{\text{regularizer}}.
\end{equation}
By allowing full autonomous error propagation during gaps, OTF applies a quadratic penalty whose weight is 1 for every step inside each gap, without requiring extra hyperparameters. Unlike GTF or STF, whose forcing strength or interval is tuned uniformly over the sequence, OTF places the full-strength penalty exactly where data are missing.

\subsubsection{Interpretation}

OTF applies the regularizer at full strength during autonomous rollouts over missing-data intervals. Because the loss is evaluated only at observed time steps, the quadratic penalty on accumulated drift appears after each gap. Minimizing this term favors parameter settings that yield contractive products of Jacobians along the teacher-forced trajectory, thereby limiting the divergence of autonomous segments over long horizons. The formulation requires no interpolation parameter; the locations and lengths of the gaps present in the data themselves determine where the strongest regularization is applied. Consequently, the approach remains simple and architecture-independent while being well-suited to dynamical system reconstruction from sparse or irregularly sampled time series.

Together with the earlier variants, OTF completes the unified regularizer perspective for observation-space forcing. We now turn to the latent-variable analogues (generalized and sparse TF), which follow the identical mathematical logic but operate directly in hidden-state space.

\subsection{Summary of Observation-Space Forcing Variants}

The four main variants (noise forcing, SS, interpolated forcing, and OTF) all augment the pure TF loss $\mathcal{L}^{\text{TF}}$ with the same class of data-dependent quadratic regularizer $R$. The table below compares them side-by-side.

\begin{sidewaystable}[htbp]
\centering
\caption{Comparison of observation-space forcing variants. All methods share the same error-propagation operator $\mathcal{P}_{t,s} = J_{xh}^{(t)} \Bigl( \prod_{k=s+1}^{t} J_{hh}^{(k-1)} \Bigr) J_{hx}^{(s)}$ evaluated along the TF trajectory.}
\label{tab:observation-variants}

\small
\begin{tabular}{p{2.8cm} p{3.8cm} p{1.8cm} p{5.2cm} p{5.8cm}}
\toprule
\textbf{Variant} & \textbf{Perturbation type} & \textbf{Weight $w_{t,s}$} & \textbf{Regularizer $R$} & \textbf{Key property / strength} \\
\midrule
Noise Forcing & i.i.d.\ Gaussian $\xi_t \sim \mathcal{N}(0,\sigma_t^2)$ 
  & $\sigma_s^2$ 
  & $\sigma^2 \sum_t \sum_{s\leq t} \|\mathcal{P}_{t,s}\|_F^2$ 
  & Cleanest variance penalty; independent of prediction error \\
\midrule
SS & Bernoulli switch $\xi_s = q_s \cdot$ (prediction error) 
  & $p_s$ 
  & $\sum_t \sum_{s\leq t} p_s \|\mathcal{P}_{t,s} (\hat{x}_s - \bar{x}_s)\|^2$ 
  & Correlated with model error; $O(p^2)$ cross-time terms dropped; cross term with the base error dropped by assumption \\
\midrule
Interpolated Forcing & Deterministic blend $\alpha_s \cdot$ (prediction error) 
  & $\alpha_s^2$ 
  & $\sum_t \sum_{s\leq t} \alpha_s^2 \|\mathcal{P}_{t,s} \delta x_s\|^2$ 
  & Smooth continuous control; constant $\alpha$ is Doya's weak TF, weight $\alpha^2$ \\
\midrule
OTF & Full autonomous in data gaps (masked loss) 
  & 1 (inside gaps) 
  & Full-strength $R$ across gaps 
  & Hyperparameter-free; weight set by the data (exact form: bound, Prop.~\ref{prop:otf-bound}) \\
\bottomrule
\end{tabular}
\end{sidewaystable}

All variants encourage contractive Jacobian products along the TF trajectory, thereby stabilizing autonomous rollouts. For noise forcing this is input-driven contraction in the sense of \citet[Theorem~3]{Lim2021-nrnn} (\cref{sec:nf-interpretation}); for scheduled sampling, interpolated forcing (weak TF), and OTF the perturbation is the model's own prediction error, so that result does not apply directly and the stabilizing reading is by analogy.
 OTF stands out as the natural choice when observations are inherently sparse or missing, since the data itself determines where the regularizer acts at maximum strength.

\section{Forcing Latent Variables}
\label{sec:latent-variables}

As we did with observation variables, we can also apply TF and its variants directly to the latent (hidden) variables. At each step, we force the hidden state $h_t \leftarrow \tilde{h}_t$. This section formulates Latent Variable Forcing, which is primarily used in strategies like GTF \citep{Hess2023-wn} and STF \citep{Mikhaeil2021-cd}. By viewing these methods through the lens of our implicit regularizer, we obtain a unified understanding of why they mitigate exposure bias and stabilize training.

\subsection{Addressing Observation Inputs in Latent Variable Forcing}

Before detailing the variants, we clarify the structural assumptions. GTF and STF are typically designed for simplified RNNs with \emph{no autoregressive input} and \emph{closed latent dynamics}.

\subsubsection*{Forcing Latent Variables with Observation Input}
A general RNN with autoregressive input has the form:
\begin{equation}
\begin{aligned}
    h_{t} &= f(h_{t-1}, x_t), \\
    \hat{x}_{t+1} &= g(h_{t}),
\end{aligned}
\end{equation}
where $f$ is the recurrent transition function and $g$ is the readout function. Forcing latent variables in this setting requires addressing both the hidden state and the observation input simultaneously.

\subsubsection*{Forcing Latent Variables without Observation Input}
A simplified RNN with no autoregressive input (closed latent dynamics) has the form:
\begin{equation}
\begin{aligned}
    h_{t} &= f(h_{t-1}), \\
    \hat{x}_{t+1} &= g(h_{t}).
\end{aligned}
\end{equation}
GTF \citep{Hess2023-wn} and STF \citep{Mikhaeil2021-cd} are based on this simplified setting. We will analyze this closed-dynamics setting to isolate the effect of forcing the latent states.

\subsection{Pure Teacher Forcing of Latents without Observation Input}

\subsubsection{Definition}
Given a sequence of ground truth observations $\{\bar{x}_t\}_{t=1}^{T}$, the objective of latent TF is to drive the hidden state towards the \emph{oracle state} $\bar{h}_t = g^{-1}(\bar{x}_{t+1})$.

For the sake of theoretical analysis, we assume throughout this section that the readout function $g$ is invertible. In practical DSR, mapping observations back to a latent state often poses an ill-posed inverse problem. To guarantee invertibility, one can impose structural constraints on the model architecture or employ specific training paradigms, such as Error Forcing \citep{Erdem-Sagtekin2025-fv}.

Assuming this invertibility holds, the \emph{teacher-forced state prediction} at step $t$ is computed by evolving the previous oracle state:
\begin{equation}
    h^{\text{TF}}_{t} = f(\bar{h}_{t-1}).
\end{equation}
The RNN is then driven purely by these one-step predictions:
\begin{equation}
\begin{aligned}
    \hat{x}_{t+1}^{\text{TF}} &= g(h^{\text{TF}}_{t}) = g(f(\bar{h}_{t-1})).
\end{aligned}
\end{equation}

The error at each time step is defined as $e^x_{t+1} = \hat{x}_{t+1}^{\text{TF}} - \bar{x}_{t+1}$, and the MSE loss is $\mathcal{L}^{\text{TF}} = \frac{1}{T} \sum_{t=1}^{T} \| e^x_{t+1} \|^2$. During training, gradients flow via BPTT. However, since the predictions are fully determined by the previous ground-truth information, the model learns to fit the teacher trajectory rather than learning stable autonomous dynamics, leading to exposure bias.

\subsection{Pure Autonomous Driving of Latents without Observation Input}

\subsubsection{Definition}
This is the extreme opposite of pure TF: there is no teacher signal injected during the rollout, and the RNN is driven purely by its autonomous update $h_t = f(h_{t-1})$.

\subsubsection{Perturbation Analysis}
To understand how errors accumulate, we decompose the total deviation $\delta h_t \coloneqq h_t - \bar{h}_t$ between the autonomous state $h_t$ and the oracle state $\bar{h}_t$ into two components: the \emph{latent autonomous drift} and the \emph{latent base error}.
\begin{equation}
    \delta h_t = h_t - \bar{h}_t = \underbrace{h_t - h_t^{\text{TF}}}_{d^h_t} + \underbrace{h_t^{\text{TF}} - \bar{h}_t}_{e^h_t}
\end{equation}
Here, $e^h_t = h_t^{\text{TF}} - \bar{h}_t = f(\bar{h}_{t-1}) - \bar{h}_t$ is the \emph{latent base error} (the mismatch between the model's best one-step prediction and the true oracle state). The term $d^h_t = h_t - h_t^{\text{TF}} = f(h_{t-1}) - f(\bar{h}_{t-1})$ is the \emph{latent autonomous drift} caused by past accumulated errors feeding back into the transition function.

To evaluate $d^h_t$, we express the past autonomous state as $h_{t-1} = \bar{h}_{t-1} + \delta h_{t-1}$. A first-order Taylor expansion of $f(h_{t-1})$ around the oracle state $\bar{h}_{t-1}$ yields:
\begin{equation}
\begin{aligned}
    f(h_{t-1}) &= f(\bar{h}_{t-1} + \delta h_{t-1}) \\
    &\approx f(\bar{h}_{t-1}) + \left. \frac{\partial f}{\partial h} \right|_{\bar{h}_{t-1}} \delta h_{t-1} \\
    &= f(\bar{h}_{t-1}) + J_{hh}^{(t-1)} \delta h_{t-1},
\end{aligned}
\end{equation}
where $J_{hh}^{(t-1)} = \left. \frac{\partial f}{\partial h} \right|_{\bar{h}_{t-1}}$ is the local Jacobian evaluated along the oracle trajectory.

Substituting this approximation back into the definition of the latent autonomous drift shows how the $f(\bar{h}_{t-1})$ terms perfectly cancel out:
\begin{equation}
\begin{aligned}
    d^h_t &= f(h_{t-1}) - f(\bar{h}_{t-1}) \\
    &\approx \Bigl( f(\bar{h}_{t-1}) + J_{hh}^{(t-1)} \delta h_{t-1} \Bigr) - f(\bar{h}_{t-1}) \\
    &= J_{hh}^{(t-1)} \delta h_{t-1} \\
    &= J_{hh}^{(t-1)} (d^h_{t-1} + e^h_{t-1}).
\end{aligned}
\end{equation}

Starting from an initial deviation $d^h_0 = 0$ (and defining $e^h_0 = h_0 - \bar{h}_0$ for notational convenience), we can recursively unroll this expression to reveal how past errors accumulate:
\begin{equation}
\label{eq:latent-unrolled-drift}
\begin{aligned}
    d^h_t
    &\approx J_{hh}^{(t-1)} \Bigl( e^h_{t-1} + d^h_{t-1} \Bigr) \\
    &\approx J_{hh}^{(t-1)} \Biggl( e^h_{t-1} + J_{hh}^{(t-2)} \Bigl( e^h_{t-2} + d^h_{t-2} \Bigr) \Biggr) \\
    &\approx J_{hh}^{(t-1)} \Biggl( e^h_{t-1} + J_{hh}^{(t-2)} \biggl( e^h_{t-2} + \dots + J_{hh}^{(1)} \Bigl( e^h_1 + J_{hh}^{(0)} e^h_0 \Bigr) \dots \biggr) \Biggr) \\
    &= \sum_{s=0}^{t-1} \Biggl( \prod_{k=s+1}^{t-1} J_{hh}^{(k)} \Biggr) J_{hh}^{(s)} e^h_s.
\end{aligned}
\end{equation}
Here, the empty product (when $s = t-1$) evaluates to $1$ by convention. This expansion explicitly shows how the latent base error injected at every past step $s$ is propagated forward through the product of Jacobians to form the current autonomous drift.

\subsubsection{Loss Decomposition and Regularizer Derivation}
Given the autonomous output prediction $\hat{x}_{t+1} = g(h_t)$, the output deviation from the ground truth decomposes symmetrically via Taylor expansion:
\begin{equation}
\begin{aligned}
    \hat{x}_{t+1} - \bar{x}_{t+1}
    &= g(h_t) - g(\bar{h}_t) \\
    &= g(\bar{h}_t + \delta h_t) - g(\bar{h}_t) \\
    &\approx J_{xh}^{(t)} \delta h_t \\
    &= J_{xh}^{(t)} (d^h_t + e^h_t) \\
    &= d^x_{t+1} + e^x_{t+1},
\end{aligned}
\end{equation}
where $J_{xh}^{(t)} = \left. \frac{\partial g}{\partial h} \right|_{\bar{h}_t}$ is the output Jacobian. Notice that $e^x_{t+1} = J_{xh}^{(t)} e^h_t \approx \hat{x}_{t+1}^{\text{TF}} - \bar{x}_{t+1}$ recovers the observation-space base error.

Substituting the unrolled latent drift \eqref{eq:latent-unrolled-drift} into the observation drift gives:
\begin{equation}
    d^x_{t+1} = J_{xh}^{(t)} d^h_t \approx \sum_{s=0}^{t-1} \mathcal{P}_{t,s} e^h_s,
\end{equation}
where $\mathcal{P}_{t,s} = J_{xh}^{(t)} \Bigl( \prod_{k=s+1}^{t-1} J_{hh}^{(k)} \Bigr) J_{hh}^{(s)}$ is the composite error-propagation operator from a latent error at step $s$ to the observation at step $t+1$.

Thus, the instantaneous squared error decomposes identically to the observation-forcing case:
\begin{equation}
\begin{aligned}
    \ell^{\text{AT}}_{t+1} &= \bigl\| d^x_{t+1} + e^x_{t+1} \bigr\|^2 \\
    &= \|e^x_{t+1}\|^2 + 2(d^x_{t+1})^\top e^x_{t+1} + \|d^x_{t+1}\|^2.
\end{aligned}
\end{equation}

Averaging over the sequence length $T$ and isolating the leading diagonal components of the variance-like penalty on the propagated latent errors, we obtain the final loss decomposition:
\begin{equation}
    \mathcal{L}^{\text{AT}} \approx \mathcal{L}^{\text{TF}} + \underbrace{ \frac{1}{T} \sum_{t=1}^{T} \sum_{s=0}^{t-1} \bigl\| \mathcal{P}_{t,s} \, e^h_s \bigr\|^2 }_{\text{regularizer } R^{\text{AT}}}.
\end{equation}
This gives the explicit regularizer form $R^{\text{AT}} = \frac{1}{T} \sum_{t=1}^{T} \sum_{s=0}^{t-1} \bigl\| \mathcal{P}_{t,s} \, e^h_s \bigr\|^2$.

\subsubsection{Interpretation}
This derivation shows that even pure autonomous driving implicitly minimizes a data-dependent quadratic regularizer on propagated errors. As discussed by \citet{Mikhaeil2021-cd}, if the spectral radius of the Jacobian product is greater than 1, the deviation will grow exponentially, leading to divergence. Minimizing $R^{\text{AT}}$ directly forces the local Jacobians to be contractive, stabilizing the autonomous trajectory relative to the oracle trajectory.

\subsection{Interpolated Latent Forcing (a.k.a.\ Generalized Teacher Forcing)}
\label{sec:latent-interpolated-teacher-forcing}

GTF \citep{Hess2023-wn} linearly interpolates between the oracle state and the model state \emph{before} applying the transition:
\begin{equation}
    \tilde{h}_{t-1} = (1-\alpha) \bar{h}_{t-1} + \alpha h_{t-1},
\end{equation}
where $0 \leq \alpha \leq 1$ is the autonomous mixing parameter.\footnote{With this convention $\alpha=0$ is pure TF and $\alpha=1$ is autonomous; \citet{Hess2023-wn} use the opposite convention, in which $\alpha$ is the forcing strength.}
The RNN is driven by this interpolated state: $h_t = f(\tilde{h}_{t-1})$.

\subsubsection{Perturbation Analysis}
Using our decomposition $h_{t-1} - \bar{h}_{t-1} = \delta h_{t-1} = d^h_{t-1} + e^h_{t-1}$, the interpolated state can be written as a small perturbation around the oracle state:
\begin{equation}
    \tilde{h}_{t-1} = \bar{h}_{t-1} + \alpha \delta h_{t-1} = \bar{h}_{t-1} + \alpha (d^h_{t-1} + e^h_{t-1}).
\end{equation}

The latent drift $d^h_t$ under GTF is the deviation of the new state from the teacher-forced prediction $h_t^{\text{TF}} = f(\bar{h}_{t-1})$. Applying the same first-order Taylor expansion to $f(\tilde{h}_{t-1})$ yields:
\begin{equation}
\begin{aligned}
    f(\tilde{h}_{t-1}) &= f(\bar{h}_{t-1} + \alpha \delta h_{t-1}) \\
    &\approx f(\bar{h}_{t-1}) + \left. \frac{\partial f}{\partial h} \right|_{\bar{h}_{t-1}} (\alpha \delta h_{t-1}) \\
    &= f(\bar{h}_{t-1}) + \alpha J_{hh}^{(t-1)} \delta h_{t-1}.
\end{aligned}
\end{equation}

Substituting this into the definition of $d^h_t$ allows the $f(\bar{h}_{t-1})$ terms to cleanly cancel out:
\begin{equation}
\begin{aligned}
    d^h_t &= f(\tilde{h}_{t-1}) - f(\bar{h}_{t-1}) \\
    &\approx \Bigl( f(\bar{h}_{t-1}) + \alpha J_{hh}^{(t-1)} \delta h_{t-1} \Bigr) - f(\bar{h}_{t-1}) \\
    &= \alpha J_{hh}^{(t-1)} \delta h_{t-1} \\
    &= \alpha J_{hh}^{(t-1)} (e^h_{t-1} + d^h_{t-1}).
\end{aligned}
\end{equation}

Unrolling this recurrence recursively demonstrates how the interpolation parameter $\alpha$ dampens the accumulation of past errors:
\begin{equation}
\begin{aligned}
    d^h_t
    &\approx \alpha J_{hh}^{(t-1)} \Bigl( e^h_{t-1} + d^h_{t-1} \Bigr) \\
    &\approx \alpha J_{hh}^{(t-1)} \Biggl( e^h_{t-1} + \alpha J_{hh}^{(t-2)} \Bigl( e^h_{t-2} + d^h_{t-2} \Bigr) \Biggr) \\
    &\approx \alpha J_{hh}^{(t-1)} \Biggl( e^h_{t-1} + \alpha J_{hh}^{(t-2)} \biggl( e^h_{t-2} + \dots + \alpha J_{hh}^{(1)} \Bigl( e^h_1 + \alpha J_{hh}^{(0)} e^h_0 \Bigr) \dots \biggr) \Biggr) \\
    &= \sum_{s=0}^{t-1} \alpha^{t-s} \Biggl( \prod_{k=s+1}^{t-1} J_{hh}^{(k)} \Biggr) J_{hh}^{(s)} e^h_s.
\end{aligned}
\end{equation}

\subsubsection{Loss Decomposition and Regularizer Derivation}
Projecting this drift into the observation space ($d^x_{t+1} \approx J_{xh}^{(t)} d^h_t$), expanding the squared norm $\|d^x_{t+1}\|^2$, and isolating the diagonal components yields the regularizer:
\begin{equation}
    \mathcal{L}^{\text{GTF}} \approx \mathcal{L}^{\text{TF}} + \underbrace{ \frac{1}{T} \sum_{t=1}^{T} \sum_{s=0}^{t-1} \alpha^{2(t-s)} \bigl\| \mathcal{P}_{t,s} \, e^h_s \bigr\|^2 }_{\text{regularizer } R^{\text{GTF}}}.
\end{equation}
This gives the explicit regularizer form $R^{\text{GTF}} = \frac{1}{T} \sum_{t=1}^{T} \sum_{s=0}^{t-1} \alpha^{2(t-s)} \bigl\| \mathcal{P}_{t,s} \, e^h_s \bigr\|^2$.

\subsubsection{Interpretation}
This formulation demonstrates that GTF smoothly interpolates between pure latent TF ($\alpha=0$) and pure latent autonomous driving ($\alpha=1$). The quadratic regularizer forces the Jacobians evaluated along the oracle trajectory to be contractive. This trajectory-level analysis from the objective-function perspective is consistent with the stability arguments of \citet{Hess2023-wn}.

\subsection{Sparse Teacher Forcing (STF)}

\subsubsection{Definition}
STF \citep{Mikhaeil2021-cd} forces the oracle signal at periodic intervals. For example, forcing every $k$ steps:
\begin{equation}
    \tilde{h}_{t} =
    \begin{cases}
        \bar{h}_{t} & \text{if } t \bmod k = 0 \quad (\text{TF mode}) \\
        h_{t} & \text{otherwise} \quad \quad \,\,\,\,\,\,\,\,\,(\text{AT mode})
    \end{cases}
\end{equation}

\subsubsection{Interpretation}
Between forcing points, the model runs purely autonomously. The quadratic penalty on accumulated drift therefore receives weight 1 inside each inter-forcing window, exactly as in pure autonomous driving. STF can be viewed as a latent-space method that creates deterministic intervals of full-strength regularization on a fixed periodic schedule. This is analogous to OTF in that both approaches apply the strongest form of the regularizer over contiguous autonomous segments; the essential differences are that STF uses a predetermined periodic schedule rather than data-determined gaps, and that it continues to evaluate loss on the full sequence rather than masking the loss to observed time steps only.

\subsection{Probabilistic Latent Teacher Forcing}

\subsubsection{Definition}
A natural stochastic generalization of STF replaces the fixed periodic schedule with a Bernoulli switch at every step, probabilistically switching between TF and AT modes:
\begin{equation}
    \tilde{h}_{t-1} =
    \begin{cases}
        \bar{h}_{t-1} & \text{with prob. } (1 - p_t) \quad (\text{TF mode}) \\
        h_{t-1} & \text{with prob. } p_t \quad \quad \,\,\,\,\,\,\,\,\,(\text{AT mode})
    \end{cases}
\end{equation}

\subsubsection{Interpretation}
This is the exact latent-space equivalent of SS. The derivation of the perturbation dynamics is identical, producing a regularizer weighted by the autonomous probability $p_s$ at the time the error is injected:
\begin{equation}
    R^{\text{Prob-Latent}} \approx \sum_t \sum_{s\leq t} p_s \bigl\| \mathcal{P}_{t,s} \, e^h_s \bigr\|^2.
\end{equation}

\subsection{Summary of Latent-Variable Forcing Variants}

All latent variants encourage contractive Jacobian products along the oracle trajectory, exactly as in the observation-space case. This completes the unified regularizer framework across both observation and latent forcing, demonstrating that all these heuristics implicitly minimize a structurally identical variance penalty.

\begin{table}[htbp]
\centering
\caption{Comparison of latent-space forcing variants (closed dynamics).}
\label{tab:latent-variants}

\small
\begin{tabularx}{\textwidth}{l X X X}
\toprule
\textbf{Variant} & \textbf{Forcing type} & \textbf{Weight $w_{t,s}$} & \textbf{Regularizer form} \\
\midrule
Pure TF (latent)       & Full latent forcing every step & 0 & $R=0$ \\
\midrule
Pure AT (latent)       & No forcing & 1 & Full $R^{\text{AT}}$ \\
\midrule
GTF (interpolated)     & Linear blend of hidden states & $\alpha^{2(t-s)}$ & Weighted by $\alpha^{2(t-s)}$ \\
\midrule
STF (sparse)           & Periodic latent forcing every $k$ steps & 1 inside windows & Full strength between forcing points \\
\midrule
Probabilistic latent   & Bernoulli switch on latent state & $p_s$ & Weighted by autonomous probability $p_s$ \\
\bottomrule
\end{tabularx}
\end{table}

All latent variants again encourage contractive Jacobian products along the teacher trajectory, exactly as in the observation-space case. This completes the unified regularizer framework across both observation and latent forcing.

\section{Consequences of the Regularizer View: The Role of the Cross Term}
\label{sec:consequences-cross-term}

Across both observation-variable forcing and latent-variable forcing, our Taylor expansions consistently revealed the same fundamental decomposition of the instantaneous squared error:
\begin{equation}
    \ell_{t+1} = \| e_{t+1} \|^2 + 2 (d_{t+1})^\top e_{t+1} + \| d_{t+1} \|^2.
\end{equation}
Whether $e$ and $d$ refer to the observation-space variables ($e^x, d^x$) or projected latent variables, the geometric structure of this decomposition is identical. Our analysis thus far has focused on how different forcing strategies weight the variance-like penalty $\| d_{t+1} \|^2$; we first discuss what this weighting implies for the balance between the two squared terms (\cref{sec:balance}). Beyond that, the inner product cross term $2 (d_{t+1})^\top e_{t+1}$ warrants distinct attention. It provides critical insights into the optimization dynamics, the mechanisms of overfitting, and potential future training paradigms.

\subsection{Balancing the Teacher-Forced Loss and the Regularizer}
\label{sec:balance}
Before turning to the cross term, consider what the decomposition says about the two remaining terms. In expectation, each forcing strategy trains on $\mathcal{L}^{\text{TF}} + R$ with $R = \sum_t \sum_{s\le t} w_{t,s}\,\|\mathcal{P}_{t,s}\,\delta x_s\|^2$, and the weights $w_{t,s}$ set how strongly propagated errors are penalized relative to the teacher-forced loss.

Pure TF is the limit $w_{t,s} = 0$. Training then sees no propagated errors at all, nothing constrains the growth of $\mathcal{P}_{t,s}$, and at inference, where the model is driven by its own predictions, past errors propagate with full weight. In this view, exposure bias is the gap between the regularizer applied during training (none) and the one implicitly in effect at test time. Pure autonomous training is the opposite limit, in which every past error is weighted fully. Early in training, when the local errors $\delta x_s$ are large and $\mathcal{P}_{t,s}$ is not yet contractive, $R$ dominates the objective, its gradients pass through long products of Jacobians, and optimization becomes unstable \citep{Pascanu2012-zt,Mikhaeil2021-cd}; in this regime the small-error assumption behind our first-order expansion no longer holds either.

The TF variants sit between these limits. Their hyperparameters (sampling probability, interpolation strength, forcing interval) can be read as choices of $w_{t,s}$ that keep $R$ large enough to shape the dynamics but small enough for training to remain stable, and adaptive schemes such as GTF, which estimates its interpolation strength from Jacobian norms during training \citep{Hess2023-wn}, adjust this balance on the fly. In OTF, the weights inside gaps are fixed at one by the observation pattern, so the balance can only be set through the variant used within observed intervals. This is why, in OTF hybrids, the interval hyperparameter should depend on the gap-length distribution; a principled choice is left to future work.

\subsection{The Overfitting Hypothesis: ``Cheating'' the Loss}
During training, the objective of BPTT is simply to minimize the total empirical loss $\sum \ell_{t+1}$. However, the decomposition reveals that BPTT has two distinct ways to achieve a low loss:
\begin{enumerate}
    \item \textbf{The desired way:} Minimize the base prediction error $\|e\|^2$ and force contractive dynamics to minimize the accumulated drift $\|d\|^2$.
    \item \textbf{The ``cheating'' way:} Exploit the cross term by aligning the autonomous drift $d_{t+1}$ in the \emph{opposite} direction of the base error $e_{t+1}$, such that $2 (d_{t+1})^\top e_{t+1} < 0$.
\end{enumerate}

Because the network has full access to the sequence history and its own parameters during training, it can adjust its hidden dynamics so that accumulated past errors ($  d  $) are aligned to partially cancel the current base prediction error ($  e  $), thereby lowering the observed training loss without necessarily improving the underlying transition function. This may artificially drive the training loss down without actually improving the underlying transition function or stabilizing the Jacobians. At inference time, when the sequence differs and this fragile, exact cancellation collapses, the unmitigated $\|d\|^2$ term explodes. We hypothesize that active exploitation of the cross term during training is one plausible contributor to the overfitting and exposure-bias phenomena commonly observed in autoregressive sequence models.

\subsection{Ergodicity and Orthogonality in the Limit}
From a statistical perspective, the base error $e_{t+1}$ (which often stems from irreducible noise or limits of model capacity at the current step) and the drift $d_{t+1}$ (which is a deterministic function of strictly past perturbations) should ideally be uncorrelated. If we assume the data-generating process is ergodic, then in the limit of infinite data, or during post-convergence inference on unseen data, the expectation over the true data distribution should vanish:
\begin{equation}
    \mathbb{E}_{\mathcal{D}}\left[ (d_{t+1})^\top e_{t+1} \right] \approx 0.
\end{equation}
In other words, under these assumptions the drift and the base error are \emph{orthogonal} in expectation; a sufficient condition is that $e_{t+1}$ is innovation-like, i.e.\ has zero conditional mean given the past, since $d_{t+1}$ depends only on past inputs. However, during finite-sample training on specific trajectories, the empirical correlation need not be zero, and we hypothesize that BPTT can exploit this by driving the correlation negative.

\subsection{Future Directions: Novel Objective Functions}
If exploiting the cross term is indeed the culprit for exposure bias and overfitting, this theoretical framework suggests novel objective functions for future work. Rather than minimizing the standard mean-squared error \(\ell = \|d + e\|^2\), one could design losses that explicitly discourage the network from aligning the autonomous drift against the base error during training. Two straightforward possibilities are
\begin{itemize}
    \item \textbf{Decoupled Optimization:} Directly optimize the sum of the squared norms without the cross term:
    \begin{equation*}
        \mathcal{L}_{\text{decoupled}} = \|d_{t+1}\|^2 + \|e_{t+1}\|^2.
    \end{equation*}
    \item \textbf{Orthogonality Penalty:} Add an explicit penalty to the original loss to minimize the squared inner product, forcing the network to keep $d$ and $e$ geometrically orthogonal:
    \begin{equation*}
        \mathcal{L}_{\text{orthogonal}} = \|d_{t+1} + e_{t+1}\|^2 + \lambda \left( (d_{t+1})^\top e_{t+1} \right)^2.
    \end{equation*}
\end{itemize}

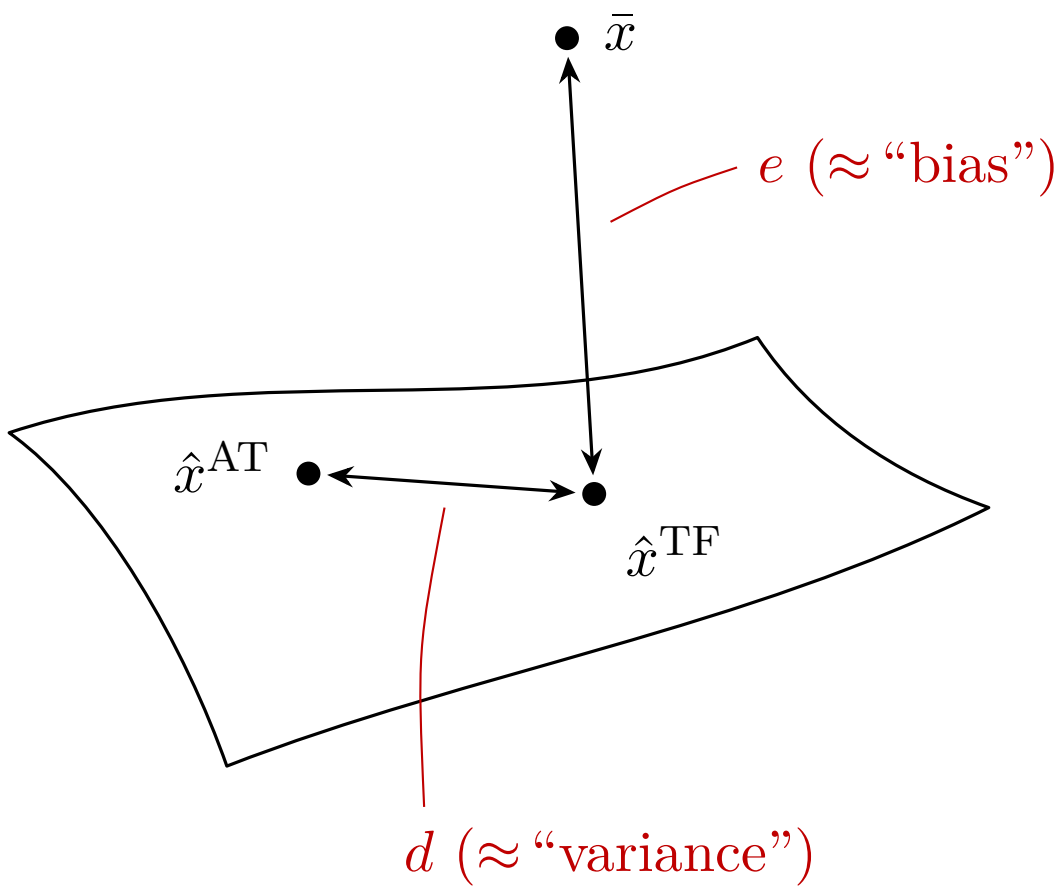
\begin{figure}[H]
    \centering
        \begin{tikzpicture}[
    x=0.9cm, y=0.9cm,
    pt/.style={circle, fill=black, inner sep=0pt, minimum size=4.5pt},
    dist/.style={<->, >={Stealth[length=5pt, width=4pt]}, semithick,
                 shorten <=3.5pt, shorten >=3.5pt},
    ann/.style={red!75!black},
    lead/.style={red!75!black, thin},
  ]
  \draw[semithick, line join=round]
    (0,1.0) .. controls (1.8,1.6) and (3.8,1.0) .. (5.5,1.7)
            .. controls (5.9,1.1) and (6.5,0.7) .. (7.2,0.45)
            .. controls (5.4,-0.45) and (3.4,-0.75) .. (1.6,-1.45)
            .. controls (1.3,-0.6) and (0.7,0.5) .. cycle;
  \coordinate (xbar) at (4.1,3.9);
  \coordinate (xtf)  at (4.3,0.55);
  \coordinate (xat)  at (2.2,0.7);
  \draw[dist] (xbar) -- (xtf);
  \draw[dist] (xat) -- (xtf);
  \node[pt] at (xbar) {};
  \node[pt] at (xtf)  {};
  \node[pt] at (xat)  {};
  \node[anchor=west]  at ($(xbar)+(0.12,0.05)$) {$\bar{x}$};
  \node[anchor=north west] at ($(xtf)+(0.08,-0.08)$) {$\hat{x}^{\mathrm{TF}}$};
  \node[anchor=east]  at ($(xat)+(-0.12,0.05)$) {$\hat{x}^{\mathrm{AT}}$};
  \node[ann, anchor=west] (elab) at (5.35,2.95) {$e$ ($\approx$\,``bias'')};
  \draw[lead] (elab.west) .. controls (4.9,2.8) .. (4.42,2.55);
  \node[ann, anchor=north west] (dlab) at (2.75,-1.75) {$d$ ($\approx$\,``variance'')};
  \draw[lead] (3.2,0.45) .. controls (3.0,-0.6) .. ($(dlab.north west)+(0.3,0)$);
\end{tikzpicture}
            \caption{Geometric decomposition in the RNN output space. It illustrates the true observation ($\bar{x}$), the teacher-forced prediction ($\hat{x}^{\text{TF}}$) constrained to the model manifold, and the autonomous prediction ($\hat{x}^{\text{AT}}$). Crucially, the base error $e$ acts as the dynamical ``bias'' (the fundamental estimation error), while the autonomous drift $d$ acts as the dynamical ``variance'' (the generalization gap incurred by unguided rollouts), illustrating a structural parallel with the statistical decomposition shown in Figure \ref{fig:info-geo}.}
  \label{fig:rnn-gaps}
\end{figure}

\subsection{Bridging to Information Geometry and Information Criteria}
\label{sec:ic-relation}
The decomposition $\|d+e\|^2 = \|d\|^2 + 2d^\top e + \|e\|^2$ relies on the Euclidean geometry of the output space (MSE). In probabilistic modeling, predictions and targets are compared through divergences (e.g., KLD) on a statistical manifold, where the Euclidean inner product generalizes to a Riemannian metric governed by the Fisher Information Matrix; this is the setting in which information criteria measure the gap between empirical training risk and expected generalization risk.

\paragraph{Relation to information criteria.}
Since the expected forced loss takes the form $\mathcal{L}^{\text{TF}} + R$, the regularizer $R$ plays the role of a generalization gap between teacher-forced training and autonomous inference. This invites a heuristic analogy with the Network Information Criterion (NIC) \citep{Murata1994-ni}, whose penalty $\frac{1}{t}\operatorname{tr}(H^{-1}J)$ estimates the gap between generalization and training error: the base error $e$ corresponds to the estimation error, the drift penalty $R$ to the generalization gap, the error-propagation operator $\mathcal{P}_{t,s}$ to the inverse Hessian $H^{-1}$, and the variances of the local errors $\delta x_s$ (or of the injected noise) to $J$. The analogy is heuristic rather than a derivation: NIC concerns parameter estimates under i.i.d.\ sampling, whereas $R$ concerns perturbations of a single trajectory. \Cref{sec:nic} recalls the NIC derivation and spells out the correspondence (\cref{tab:nic-dictionary}). A rigorous version would need a sampling distribution over training trajectories, so that $R$ becomes an expectation over the data-generating process, together with an asymptotic argument (in sequence length or number of sequences) showing that the drift penalty estimates the trajectory-level generalization gap.

\section{Conclusion}
\label{sec:conclusion}

We have developed a perturbation analysis around the teacher-forced trajectory, linearized to first order in the propagated errors, that expresses noise forcing, scheduled sampling, interpolated forcing, opportunistic teacher forcing, and their latent-space counterparts (GTF, STF, probabilistic latent forcing) as the pure TF loss plus a data-dependent quadratic regularizer on prediction errors propagated through products of Jacobians. The methods differ only in the weights $w_{t,s}$ with which this penalty is applied. In this view, controlling Jacobian propagation is not merely a numerical convenience but is what these heuristics implicitly optimize. For OTF, the penalty acts at full strength exactly inside observation gaps, its placement is determined by the data rather than by a forcing hyperparameter, and its quadratic part is bounded above by the gap length times the diagonal penalty (\cref{prop:otf-bound}). The same decomposition contains a cross term between base error and autonomous drift, which we hypothesize may be exploited during training and contribute to overfitting and exposure bias, and it admits a heuristic analogy with the complexity penalty of the Network Information Criterion (\cref{sec:ic-relation,sec:nic}).

\paragraph{Limitations.} The drift is linearized to first order while the squared loss is kept exact, and the term $e^\top d^{(2)}$ involving network Hessians is neglected (for noise forcing this is the term $\hat Q$ of \citet{Lim2021-nrnn}); the analysis assumes smooth dynamics and small deviations from the TF trajectory, which for OTF and autonomous segments requires small local errors and gaps that are short relative to the time scale of error amplification; for strongly chaotic dynamics or long gaps the expansion may break down. The contraction that the regularizer promotes is contraction along the TF trajectory under the given input; only for noise forcing does this match the input-driven setting of \citet[Theorem~3]{Lim2021-nrnn}, and we do not show that it implies stability of the autonomous model's attractor. For deterministic schemes (interpolated forcing, GTF, STF, and OTF), the diagonal form of the regularizer relies on an additional decorrelation assumption across time steps; only the OTF upper bound of \cref{prop:otf-bound} is free of it. In several variants the cross term between base error and drift is set aside rather than shown to be small. The latent-space analysis assumes an invertible readout. The OTF regularizer is defined with respect to unobserved ground-truth values inside gaps and is therefore an analysis device, not a computable training objective. The cross-term account of overfitting is a hypothesis, and the NIC connection is a heuristic analogy rather than a derivation; making it rigorous would require a sampling distribution over trajectories and an asymptotic argument.
 Finally, the present work is purely theoretical; numerical validation of the predicted regularizer, of the bound, and of the cross-term hypothesis is left to forthcoming work.

\appendix

\section{Heuristic Connection to Information Criteria (AIC/TIC/NIC)}
\label{sec:nic}

This appendix expands the heuristic analogy summarized in \cref{sec:ic-relation}. It is not used in any derivation in the main text.

The quadratic regularizer $R$ derived above is not merely a convenient rewriting of the expected loss; it admits a statistical reading that parallels
 the classical derivations of Akaike's Information Criterion (AIC), Takeuchi's Information Criterion (TIC), and the Network Information Criterion (NIC) \citep{Akaike1974-fi,Takeuchi1976-ac,Murata1994-ni}.

\subsection{Brief Derivation of NIC}

Consider a parametric model with loss function $l(\theta; x, y)$ and parameter $\theta \in \mathbb{R}^k$. Let $L_t(\theta)$ be the empirical (training) risk on $t$ i.i.d.\ samples from the true data distribution $\mathcal{D}$, and $L(\theta) = \mathbb{E}_{\mathcal{D}}[l(\theta; x, y)]$ the true expected risk. Let $\hat{\theta}_t$ be the minimizer of $L_t(\theta)$. Following \citet{Murata1994-ni}, we write $q$ for the true distribution (here $\mathcal{D}$) and $q^*$ for the empirical distribution of the $t$ training samples, so that $L(\theta)$ and $L_t(\theta)$ are the expected loss under $q$ and $q^*$, respectively.

Under standard regularity conditions, a second-order Taylor expansion of both risks around the best-fitting parameter $\theta_0$ and asymptotic M-estimation theory yield
\[
\sqrt{t}\,(\hat{\theta}_t - \theta_0) \ \xrightarrow{d}\ \mathcal{N}(0, H^{-1} J H^{-1}),
\]
where
\begin{align*}
    H &= \mathbb{E}_{\mathcal{D}}[\nabla_\theta^2 l(\theta_0; x,y)], \\
    J &= \mathbb{E}_{\mathcal{D}}[\nabla_\theta l(\theta_0; x,y) \, (\nabla_\theta l(\theta_0; x,y))^\top].
\end{align*}
The difference between expected generalization error and training error then expands as
\[
\mathbb{E}_{\mathcal{D}}[L(\hat{\theta}_t)] - \mathbb{E}_{\mathcal{D}}[L_t(\hat{\theta}_t)] \approx \frac{1}{t} \operatorname{tr}(H^{-1} J).
\]
Thus an asymptotically unbiased estimator of the generalization error (the Network Information Criterion) is
\[
\text{NIC} = L_t(\hat{\theta}_t) + \frac{1}{t} \operatorname{tr}(H^{-1} J).
\]
When the model is correctly specified, $H = J$ (Fisher information) and $\operatorname{tr}(H^{-1} J) = k$, recovering the familiar AIC penalty $2k$.

\begin{figure}
    \centering
    \begin{tikzpicture}[
    x=0.85cm, y=0.85cm,
    pt/.style={circle, fill=black, inner sep=0pt, minimum size=4.5pt},
    dist/.style={<->, >={Stealth[length=5pt, width=4pt]}, semithick,
                 shorten <=3.5pt, shorten >=3.5pt},
    ann/.style={red!75!black},
    lead/.style={red!75!black, thin},
  ]
  \draw[semithick, line join=round]
    (1.6,1.9) .. controls (2.2,3.4) and (4.5,3.15) .. (6.5,3.25)
              .. controls (7.6,3.3) and (8.0,3.5) .. (8.25,4.2)
              .. controls (8.9,3.4) and (10.0,3.5) .. (10.9,3.25)
              .. controls (9.5,2.1) and (8.0,1.3) .. (5.5,1.3)
              .. controls (4.3,1.3) and (3.8,1.0) .. (3.45,0.65)
              .. controls (3.0,1.4) and (2.2,1.7) .. cycle;
  \coordinate (qs)   at (4.05,5.05);
  \coordinate (q)    at (5.8,5.25);
  \coordinate (phat) at (4.17,2.42);
  \coordinate (popt) at (5.85,2.58);
  \draw[dist] (qs) -- (phat);
  \draw[dist] (q) -- (phat);
  \draw[dist] (q) -- (popt);
  \draw[dist] (phat) -- (popt);
  \foreach \p in {qs,q,phat,popt} {\node[pt] at (\p) {};}
  \node[anchor=south] at ($(qs)+(0,0.18)$) {$q^{*}$};
  \node[anchor=west]  at ($(q)+(0.18,0)$) {$q$};
  \node[anchor=east]  at ($(phat)+(-0.25,-0.05)$) {$\hat{P}$};
  \node[anchor=west]  at ($(popt)+(0.3,-0.05)$) {$P_{\mathrm{opt}}$};
  \node[ann, align=center, anchor=south] (tr) at (1.6,5.75) {Empirical\\ Training Error};
  \draw[lead] (tr.south) .. controls (2.0,4.2) .. (3.75,4.05);
  \node[ann, anchor=south] (ge) at (5.3,6.75) {Generalization Error};
  \draw[lead] (ge.south) .. controls (4.95,5.6) .. (4.9,4.45);
  \node[ann, anchor=west] (bi) at (7.1,5.05) {Bias};
  \draw[lead] (bi.west) .. controls (6.6,4.5) .. (6.15,4.3);
  \node[ann, anchor=north] (va) at (4.95,-0.1) {Variance};
  \draw[lead] (5.05,2.3) .. controls (4.85,1.2) .. (va.north);
\end{tikzpicture}
    \caption{Schematic illustration of the geometric decomposition of the loss in statistical learning theory, in the notation of \citet[Fig.~1]{Murata1994-ni}. It shows the true distribution ($q$), the empirical distribution of the training sample ($q^*$), the optimal model $P_{\text{opt}} = p(\theta_0)$ (closest to $q$ in the model family), and the estimated model $\hat{P} = p(\hat{\theta}_t)$. The arrows correspond to the empirical training error ($q^*$ to $\hat{P}$), the generalization error ($q$ to $\hat{P}$), the bias ($q$ to $P_{\text{opt}}$), and the variance ($\hat{P}$ to $P_{\text{opt}}$).}
    \label{fig:info-geo}
\end{figure}
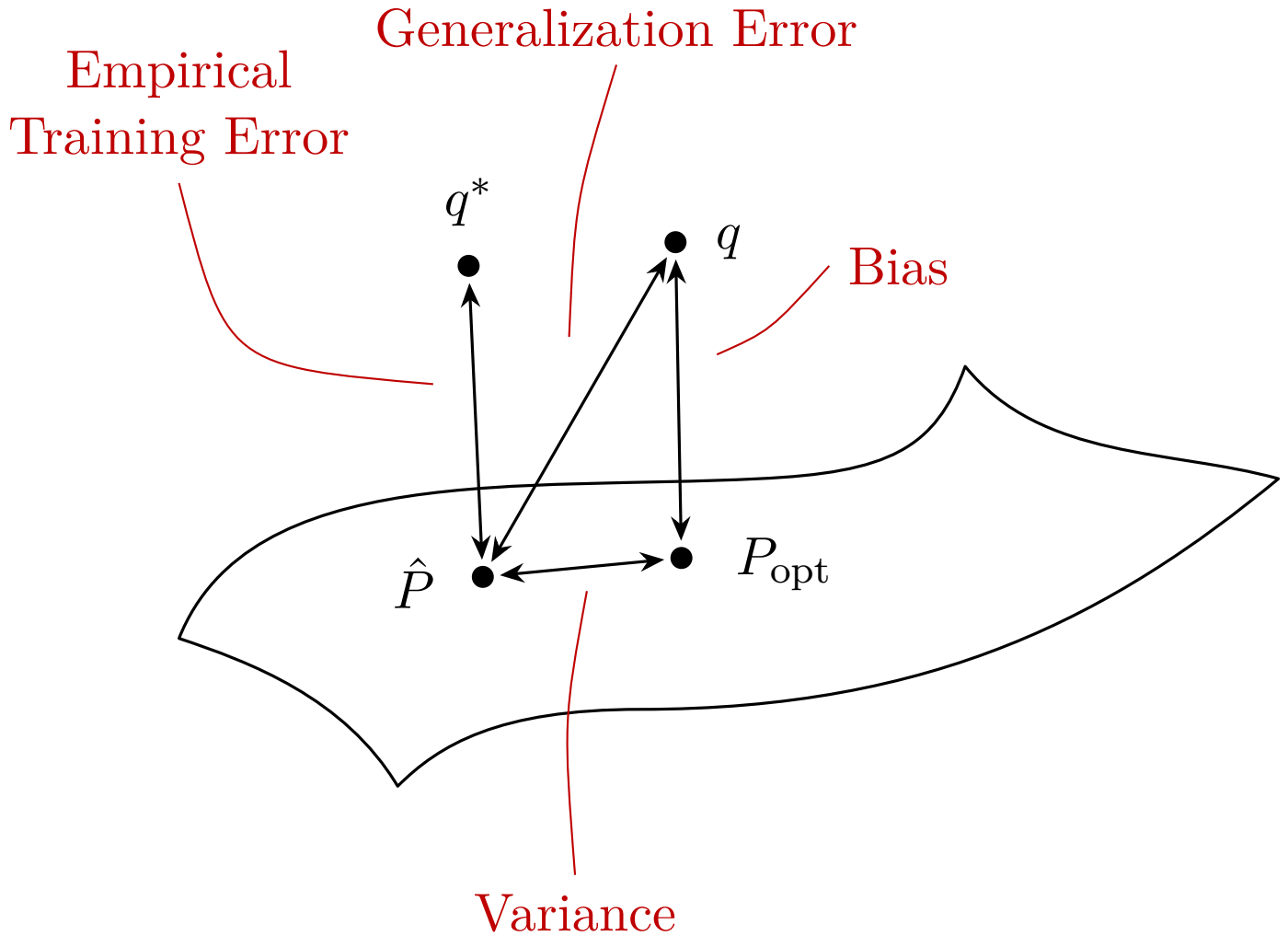

\subsection{Correspondence to the Dynamical Regularizer}

To demystify the connection between classical statistical learning theory and our dynamical regularizer, we propose a heuristic ``dictionary'' between the two domains.
 In standard statistical estimation, we distinguish between the \textbf{estimation error} (how well the model fits the empirical training data) and the \textbf{generalization error} (how well the model performs on the true, underlying distribution). The difference between them is the \textbf{generalization gap}, which Information Criteria like NIC approximate via a complexity penalty.

In the context of autoregressive sequence modeling, these concepts can be put in loose correspondence with the components of our geometric decomposition
 $\ell = \|d+e\|^2$. A useful conceptual mapping between the two frameworks is the following:
\begin{itemize}
    \item \textbf{Base Error ($e$) $\longleftrightarrow$ Estimation Error:} The error along the Teacher-forced trajectory represents the fundamental capacity limit of the model when perfectly guided by data. This is the empirical training risk.
    \item \textbf{Autonomous Drift ($d$) $\longleftrightarrow$ Generalization Gap:} The drift caused by unrolling the autonomous dynamics represents the penalty paid when the model is forced to operate independently. The variance of this drift, $\|d\|^2$ (our regularizer $R$), plays a role analogous to the NIC complexity penalty $\frac{1}{t}\operatorname{tr}(H^{-1}J)$.
    \item \textbf{Total Autonomous Error ($d+e$) $\longleftrightarrow$ Generalization Error:} The final error at inference time is the sum of the estimation error and the generalization gap.
\end{itemize}

Table \ref{tab:nic-dictionary} summarizes the conceptual correspondences we propose between the two frameworks.

\begin{table}[htbp]
\centering
\caption{Heuristic analogy (not an equivalence) between classical statistical learning theory (NIC) and the dynamical regularizer framework.
}
\small
\begin{tabular}{p{4.5cm} c p{8.6cm}}
\toprule
\textbf{Statistical Learning (NIC)} & & \textbf{Dynamical Regularizer (RNN)} \\
\midrule
True Distribution $q(x,y)$ & $\longleftrightarrow$ & Ground-truth observation sequence $\bar{x}$ \\
Ideal Parameter $\theta_0$ & $\longleftrightarrow$ & TF trajectory $h^{\text{TF}}$ (Ideal guided state) \\
Estimated Parameter $\hat{\theta}_t$ & $\longleftrightarrow$ & Autonomous (AT) trajectory $h$ (Actual unguided state) \\
Score $\nabla_\theta l(\theta_0)$ & $\longleftrightarrow$ & Local prediction error $\delta x_s$ or injected noise $\xi_s$ \\
Fisher Info / Covariance $J$ & $\longleftrightarrow$ & Variance of injected local errors (e.g., $\sigma^2 I$ or $p_s \delta x_s^2$) \\
Hessian $H^{-1}$ & $\longleftrightarrow$ & Error-propagation operator $\mathcal{P}_{t,s}$ (Product of Jacobians) \\
\midrule
\textbf{Estimation Error} $L_t(\hat{\theta}_t)$ & $\longleftrightarrow$ & \textbf{Base Error} $\|e\|^2$ (Training loss along TF trajectory) \\
\textbf{Generalization Gap} $\frac{1}{t}\operatorname{tr}(H^{-1}J)$ & $\longleftrightarrow$ & \textbf{Autonomous Drift} $\|d\|^2$ (Accumulated regularizer $R$) \\
\textbf{Generalization Error} $L(\hat{\theta}_t)$ & $\longleftrightarrow$ & \textbf{Autonomous Loss} $\mathbb{E}_{\mathcal{D}}[\|d+e\|^2]$ (Inference loss) \\
\bottomrule
\end{tabular}
\label{tab:nic-dictionary}
\end{table}

As shown in the table and illustrated in Figure \ref{fig:info-geo} and Figure \ref{fig:rnn-gaps}, the composite error-propagation operator $\mathcal{P}_{t,s}$ plays the role of a dynamical sensitivity matrix that propagates a perturbation from time $s$ to the output at time $t$. This operator can be viewed as a dynamical counterpart of the inverse Hessian
 $H^{-1}$ that appears inside the trace of NIC, while the local error variances correspond to $J$. The weighting factors $w_{t,s}$ (noise variance $\sigma^2$, autonomous probability $p_s$, squared interpolation parameter $\alpha_s^2$, or $1$ inside OTF gaps) correspond to the effective degrees-of-freedom scaling.

The generalization gap therefore satisfies the parallel relation:
\begin{equation}
\text{generalization gap} = \text{generalization error} - \text{train error}
\qquad\Longleftrightarrow\qquad
\mathbb{E}_{\mathcal{D}}[\mathcal{L}^{\text{AT}}] - \mathcal{L}^{\text{TF}} \approx R.
\end{equation}

This connection supplies a conceptual parallel, expressed in the language of classical statistical learning theory, between the quadratic penalty derived above and the complexity term that appears in information criteria. One interpretation consistent with the mathematics is that minimizing the regularizer \( R = \|d\|^2 \) favors parameter settings whose Jacobian products are contractive along the teacher-forced trajectory. Whether this mechanism is sufficient to produce stable long-horizon rollouts in practice remains an empirical question that lies outside the scope of the present derivation.

In summary, the perturbation analysis developed in this paper yields
 an explicit quadratic regularizer on autonomous drift. We have also noted certain formal similarities between this regularizer and the complexity penalty that appears in classical information criteria such as the Network Information Criterion. These similarities are suggestive but remain loose; the two frameworks operate on different mathematical objects and rest on different sets of assumptions. Whether the analogy can be made rigorous, or whether it offers genuine insight into generalization in autoregressive sequence models, is an open question that lies beyond the derivations presented here.

\subsection{Estimation Error, Generalization Error, and the Cross Term}

The discussion of Information Criteria brings us full circle to the geometric insights from Section \ref{sec:consequences-cross-term}. The discrepancy between the empirical training risk and the true generalization risk can be understood through the lens of the inner product cross term $2d^\top e$.

During training, the empirical \textbf{estimation error} may be artificially lowered, under the hypothesis of \cref{sec:consequences-cross-term}, by the network exploiting
 the negative cross term ($2d^\top e < 0$) to hide the accumulated drift. However, the true \textbf{generalization error} evaluates the model on unseen data or in the infinite-sample limit, where, under ergodicity and the assumption that the base error is innovation-like (conditionally zero-mean given the past), the past drift $d$ and the current base error $e$ are uncorrelated in expectation ($\mathbb{E}_{\mathcal{D}}[d^\top e] \approx 0$).

When this deceptive cross term vanishes at test time, the previously hidden variance penalty $\|d\|^2$ is fully exposed. Therefore, under the hypothesis that the cross term is actively exploited during training, the generalization gap would be expected to contain a contribution proportional to the uncancelled regularizer \( R \). The NIC penalty term \(\frac{1}{t}\operatorname{tr}(H^{-1}J)\) provides a classical statistical estimator of an analogous gap; the parallel suggests that mitigating the autonomous drift may be related to improving generalization, but establishing a rigorous quantitative link remains an open question.

\bibliography{refs}

\end{document}